\documentclass{article}
\usepackage[T1]{fontenc}
\usepackage[utf8]{inputenc}
\usepackage{microtype,graphicx,booktabs}
\usepackage[hyperfootnotes=false]{hyperref}

\let\preprintContentsLine\addcontentsline
\usepackage[preprint]{icml2027}
\let\addcontentsline\preprintContentsLine
\ifdefined\pdfglyphtounicode
  \pdfglyphtounicode{mapsto}{21A6}
  \pdfglyphtounicode{summationtext}{2211 FE01}
  \pdfglyphtounicode{summationdisplay}{2211 FE02}
  \pdfglyphtounicode{parenlefttp}{239B}
  \pdfglyphtounicode{parenleftbt}{239D}
  \pdfglyphtounicode{parenrighttp}{239E}
  \pdfglyphtounicode{parenrightbt}{23A0}
\fi
\usepackage{amsmath,amssymb}
\usepackage{tikz}
\usetikzlibrary{arrows.meta}
\usepackage{array,tabularx,xspace,xurl,placeins,enumitem}
\newcommand{\Z}{\mathbf{Z}}
\newcommand{\Zspace}{\mathcal{Z}}
\newcommand{\UZ}{U_{\!Z}}
\newcommand{\Sspec}{\mathcal{S}}
\newcommand{\method}{\textsc{SCTC}\xspace}

\hypersetup{pdfsubject={Preprint}}
\usepackage{etoolbox}
\newcommand{\icmlAuthorThanks}[1]{\gdef\internshipNote{#1}}
\makeatletter
\renewcommand{\ICML@preprint}{\textit{Preprint.}}
\pretocmd{\icmlauthor}{\let\icmlNumberSep\@empty}
  {}{\PackageError{preprint}{Unexpected author format}{}}
\patchcmd{\@pa}
  {\textsuperscript{\arabic{@affil#1}\,}}
  {\textsuperscript{\icmlNumberSep\arabic{@affil#1}\,}\def\icmlNumberSep{\!,}}
  {}{\PackageError{preprint}{Unexpected affiliation number format}{}}
\patchcmd{\printAffiliationsAndNotice}
  {\else {\bf AUTHORERR: Missing \textbackslash{}icmlcorrespondingauthor.} \fi}
  {\fi}
  {}{\PackageError{preprint}{Unexpected author notice format}{}}
\patchcmd{\printAffiliationsAndNotice}
  {\hspace*{-\footnotesep}}{\raggedright\hspace*{-1.8em}}
  {}{\PackageError{preprint}{Unexpected affiliation format}{}}
\makeatother

\icmltitlerunning{Coding Agents as Task Compilers}

\begin{document}
\twocolumn[
  \icmltitle{Coding Agents as Task Compilers:\texorpdfstring{\\}{ }From Specifications to State-Centric Visual Control Specialists}
  \icmlsetsymbol{equal}{*}
  \icmlsetsymbol{intern}{\textdagger}
  \begin{icmlauthorlist}
    \let\thanks\icmlAuthorThanks
    \icmlauthor{Zijing Wu\thanks{Work done during internship at Huawei.}}{equal,intern,ustc}
    \icmlauthor{Honghua Dong}{equal,huawei}
    \icmlauthor{Guo An}{huawei}
    \icmlauthor{Yuhao Yan}{intern,zju}
    \icmlauthor{Xiang Wang}{ustc}
    \icmlauthor{Qi Tian}{gdlab,huawei}
  \end{icmlauthorlist}
  \icmlaffiliation{ustc}{\,University of Science and Technology of China\newline}
  \icmlaffiliation{huawei}{\,Huawei Technologies Ltd.\newline}
  \icmlaffiliation{zju}{\,Zhejiang University\newline}
  \icmlaffiliation{gdlab}{\,Guangdong Laboratory of Artificial Intelligence and Digital Economy (SZ)}
  \icmlkeywords{Coding agents, task compilation, visual control, state representation, program synthesis}
  \vskip 0.3in
]
\printAffiliationsAndNotice{%
  \icmlEqualContribution\unskip.\quad
  \textsuperscript{\textdagger}\,\internshipNote\newline}

\begin{abstract}
In visual control, a coding agent can build the controller rather than be the controller. Using a general-purpose coding agent as the online controller requires repeated model calls during each episode, incurring latency and inference cost. We instead concentrate coding-agent computation in development and formulate \emph{task compilation}: compiling a task or task family into a reusable specialist that thereafter executes independently through a fixed runtime interface. We instantiate this idea with \emph{State-Centric Task Compilation} (\method), which organizes the specialist around a task-state and memory module $\Z$, a visual encoder $E$, and a control policy $P$. The state interface separates the information estimated from images, retained across time, and used for control, providing a compatibility boundary for goal-conditioned reuse and localized recompilation. Across the evaluated manipulation tasks and games, coding agents construct effective frozen specialists. In Craftax, a specialist compiled by Astra achieves similar mean reward to Astra playing the game directly, with about $70\times$ shorter episode runtime. In object pushing, updating only the visual encoder restores success under visual perturbations, while adding a generalization requirement to the specification improves performance on unseen shapes. In Minecraft, frozen specialists use screenshots and keyboard/mouse actions to craft a stone pickaxe within five minutes in unseen worlds. These results show that coding agents can turn task specifications into reusable visual control specialists with low execution overhead.
\end{abstract}
\newpage

\begingroup
\setlist[enumerate,1]{leftmargin=1.5em,topsep=2pt,itemsep=2pt,parsep=0pt}
\section{Introduction}
\begin{figure*}[t]
  \centering
  \includegraphics[width=\linewidth]{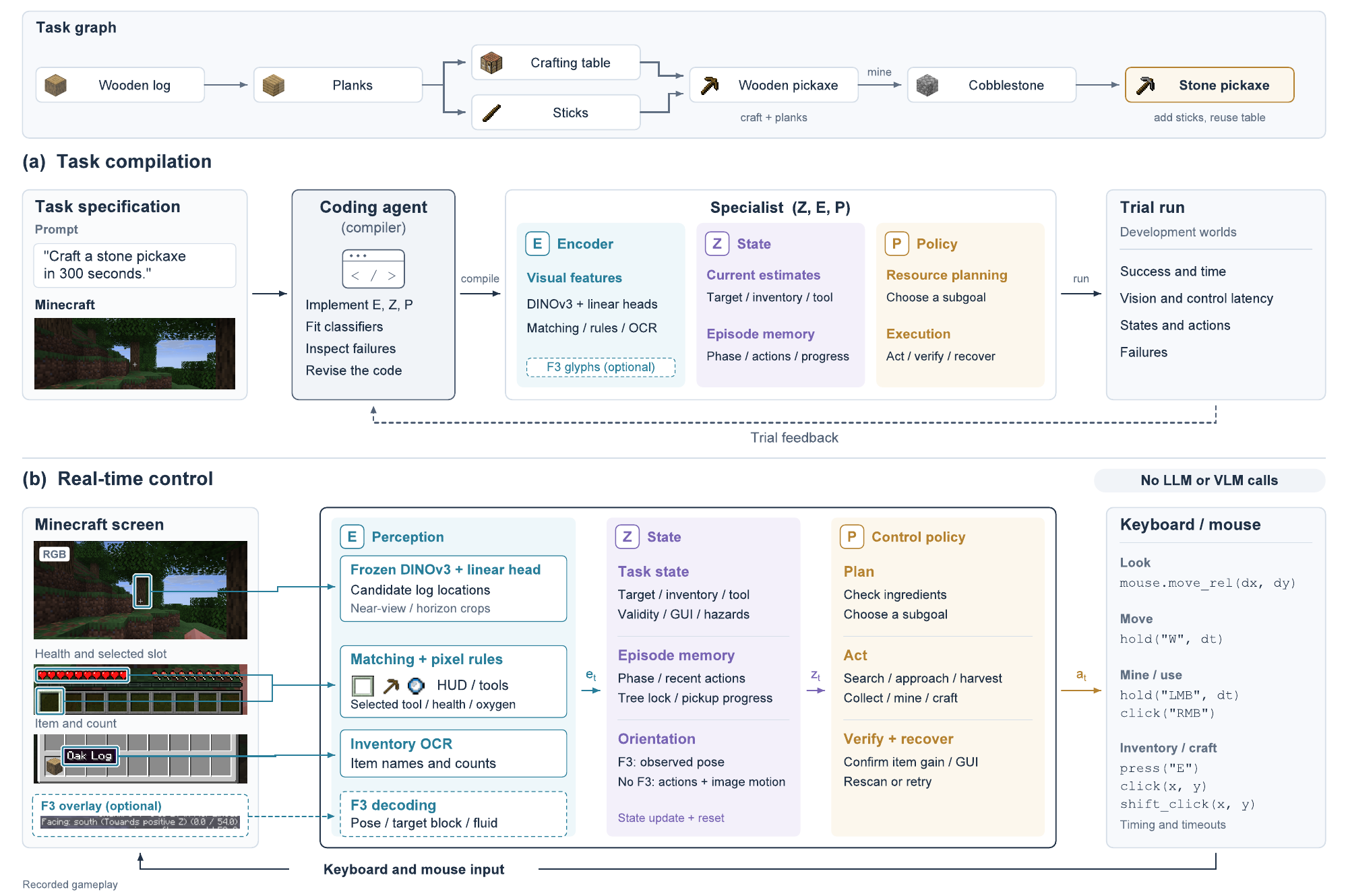}
  \caption{\textbf{A coding agent builds the controller rather than remaining in the control loop.} (a) The coding agent tests and revises the specialist during development. (b) During play, the program stays fixed while its task state changes with each observation.}
  \label{fig:pipeline}
\end{figure*}

General-purpose coding agents can write and execute code, then revise it using feedback~\citep{yang2024sweagent,wang2025openhands}. Recent agents also support computer use, allowing them to inspect screenshots and interact with graphical interfaces through keyboard and mouse actions~\citep{openai2026computeruse}. When used as online visual controllers, these agents select actions through repeated model calls, adding latency and inference cost~\citep{elmaaroufi2026}.

We instead move these capabilities into development, allowing the agent to construct a visual control specialist that later executes independently. We formulate this separation as \emph{task compilation}: task specifications define the objective and runtime interface, while development interaction guides specialist construction. The specialist runs without its constructor, amortizing construction cost across executions. This perspective connects language-generated policies~\citep{liang2022}, reusable skills~\citep{wang2023}, executable world models~\citep{tang2024}, and feedback-guided controller revision~\citep{elmaaroufi2026} through the separation of construction and execution.

This separation shifts attention to the construction problem: which information should connect visual observations to decisions? Consider making a stone pickaxe in Minecraft, our running example in Figure~\ref{fig:pipeline}. Crafting recipes determine the required materials and intermediate tools, but the specialist must still locate a tree, retain its target during approach, and check whether mining added material to the inventory. Tracking the target, inventory validity, and task phase requires visual evidence, state-maintenance rules, and control procedures that use this information. The compiler must develop these components together.

We introduce \emph{State-Centric Task Compilation} (\method) to organize the compiled artifact around three coupled components (ZEP): a task-state and memory module $\Z$, a visual encoder $E$, and a control policy $P$. This design separates current visual evidence, maintained task state, and control through an explicit interface, allowing their implementations to vary while preserving the information expected by the retained components. State, encoding, and control may each be structured, learned, or hybrid.

This interface supports reuse across task instances and component revisions. A frozen pushing specialist can process new goal images through the same interface. An updated inventory reader can accommodate appearance changes while preserving state maintenance and crafting logic. These dependencies guide what to reuse and what to recompile.

Our contributions are threefold:
\begin{enumerate}
    \item \textbf{Task compilation as a practical approach to visual control.} We find that coding agents can use task specifications and development interaction to construct executable visual control specialists that later act independently of their constructor. Across manipulation tasks and games, independently compiled artifacts achieve useful task performance after freezing.
    \item \textbf{State-centric interfaces for reuse and localized recompilation.} We propose to organize the task-state and memory module ($\Z$), visual encoder ($E$), and control policy ($P$) around an explicit state interface. This interface provides a compatibility boundary: new runtime task inputs can reuse the frozen specialist, while perception can be replaced when the retained state and control components remain compatible.
    Requiring ZEP also improves performance in a long-horizon task.
    \item \textbf{Reusable, inspectable, and efficient visual specialists.} Our experiments examine the practical benefits of task compilation: reuse across task instances and component revisions, inspectable implementations and development histories, and independent closed-loop execution with reduced deployment overhead. Compiled specialists execute locally, concentrating coding-agent computation in construction and subsequent revision and amortizing its cost across repeated deployments.
\end{enumerate}

\endgroup
\section{From Specifications to Specialists}
\label{sec:prelim}

The task specification tells the coding agent what to achieve and which observations and actions the specialist can use.
The agent chooses how to implement it.

\subsection{Task Compilation}

Let $\sigma$ denote the specification of a task or task family.
A compiler $C$, configured with the tools, resources and constraints available during development, produces a specialist
\begin{equation}
  \Sspec^\star = C(\sigma).
  \label{eq:compiler}
\end{equation}
It may synthesize a program in one pass, search over candidates, train a model or revise a program through interaction.
Once we select a specialist, we freeze its code, weights, assets and rules for updating and resetting memory.

\begin{figure}[!t]
\centering
\definecolor{tcInk}{HTML}{172F4D}
\definecolor{tcSoft}{HTML}{4D6680}
\definecolor{tcMain}{HTML}{1D508E}
\definecolor{tcTeal}{HTML}{087872}
\definecolor{tcTrial}{HTML}{985604}
\begin{tikzpicture}[
  x=1pt,y=1pt, line cap=round,line join=round,
  tclabel/.style={font=\sffamily\bfseries\fontsize{8.55}{10}\selectfont,text=tcInk,inner sep=0pt},
  stage/.style={tclabel,minimum width=70pt,minimum height=22pt,rounded corners=3pt,line width=1.05pt},
  patharrow/.style={line width=1.1pt,-{Stealth[length=4.3pt,width=4.7pt]}},
  outline/.style={draw=tcSoft,line width=1.05pt}
]
\path[use as bounding box] (0,16) rectangle (232,-68);
\draw[tcSoft!38,line width=.55pt] (1,-19) -- (231,-19);
\begin{scope}[shift={(31,7.5)},outline]
  \draw[rounded corners=.7pt] (-6.5,-7.6)--(-6.5,7.6)--(2.2,7.6)--(6.5,3.3)--(6.5,-7.6)--cycle;
  \draw (2.2,7.6)--(2.2,3.3)--(6.5,3.3);
  \draw (-2.5,1)--(-4.7,-1.1)--(-2.5,-3.2) (-.85,-4.1)--(.85,1.8) (2.5,1)--(4.7,-1.1)--(2.5,-3.2);
\end{scope}
\node[tclabel] at (31,-8.9) {Source code};
\node[stage,draw=tcSoft] (cc) at (116,0) {Compiler};
\begin{scope}[shift={(201,7.2)},outline]
  \draw[rounded corners=1.5pt] (-10,-7) rectangle (10,7);
  \draw (-10,3.3)--(10,3.3);
  \foreach \x in {-7.4,-5.1,-2.8} {\fill[tcSoft] (\x,5.1) circle(.6pt);}
  \draw[line width=1.2pt] (-5.5,.5)--(-2.5,-1.6)--(-5.5,-3.7) (0,-3.7)--(4.7,-3.7);
\end{scope}
\node[tclabel] at (201,-8.9) {Executable};
\draw[patharrow,tcSoft] (62,0)--(cc.west);
\draw[patharrow,tcSoft] (cc.east)--(170,0);
\begin{scope}[shift={(14,-35)},rotate=-43]
  \draw[tcInk,line width=3.2pt] (0,-7.8)--(0,6);
  \draw[tcTrial!65!orange,line width=1.45pt] (0,-7.6)--(0,5.3);
  \path[draw=tcInk,fill=tcSoft!18,line width=1pt]
    (-9,1.4) .. controls (-5.8,9) and (5.8,9) .. (9,1.4)
    .. controls (4.7,4.6) and (-4.7,4.6) .. cycle;
\end{scope}
\draw[tcTeal,line width=1pt] (30,-35) circle (5.3pt);
\draw[tcTeal,line width=1pt] (30,-31.8)--(30,-35)--(32.3,-36.3);
\node[tclabel,text=tcTeal] at (49,-35) {300\,s};
\node[tclabel] at (31,-52.5) {Specification};
\node[stage,draw=tcMain,fill=tcMain,text=white] (ca) at (116,-39) {Coding agent};
\draw[patharrow,tcMain] (62,-39)--(ca.west);
\draw[patharrow,tcMain] (ca.east)--(170,-39);
\draw[patharrow,tcTrial,rounded corners=4pt,line width=.95pt]
   (146,-50)--(146,-64)--(86,-64)--(86,-50);
\node[tclabel,fill=white,text=tcTrial,inner xsep=2.5pt,font=\sffamily\bfseries\fontsize{8.1}{9}\selectfont] at (116,-64) {Feedback};
\foreach \part/\pos/\hue in {E/182/00769D,Z/201/6551B4,P/220/995608}{
  \definecolor{tcUnit}{HTML}{\hue}
  \node[tclabel,rounded corners=2.4pt,draw=tcUnit,fill=tcUnit!5,text=tcUnit,
        minimum width=14.6pt,minimum height=14.6pt,line width=1pt] at (\pos,-35) {\part};
}
\node[tclabel] at (201,-52.5) {Specialist};
\end{tikzpicture}
\caption{\textbf{Task compilation separates what to achieve from how to implement it.} A conventional compiler translates a given procedure. A coding agent chooses and tests a procedure for crafting a stone pickaxe within 300 seconds.}
\label{fig:compiler_compare}
\end{figure}
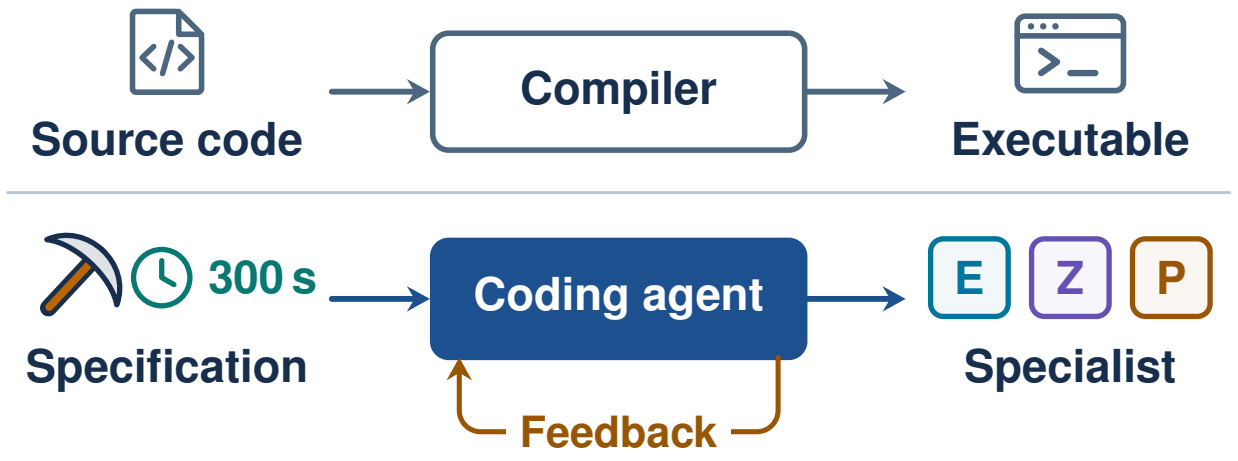

Although the program is fixed, its inputs and memory can vary across episodes.
Let $\mathcal G_\sigma$ be the set of goals allowed by $\sigma$ and $g\in\mathcal G_\sigma$ the goal for an episode.
At time $t$, the history $h_t=(I_0,a_0,\ldots,I_t)$ records all images observed so far and the actions the specialist took between observations.

The specialist maps the history and goal to its next action
\begin{equation}
  \Sspec^\star:(h_t,g)\longmapsto a_t,
  \qquad g\in\mathcal G_\sigma.
  \label{eq:runtime_general}
\end{equation}
For a fixed objective such as crafting a stone pickaxe, $\mathcal G_\sigma$ has one element and we can omit $g$.
In PushObj, $g$ is an image of the object in its target pose.
The contour in this image varies with the shape of the object.
We hold the target position and orientation fixed.
This lets us test whether a single program can handle shapes it never encountered during development.

\subsection{Specialization and Reuse}

Figure~\ref{fig:compiler_compare} compares task compilation with conventional compilation.
An ahead-of-time compiler translates a source program into target code that preserves the behavior of the source~\citep{leroy2009,llvmir2026,llvmpasses2026}.
A task specification defines the objective and the runtime interface, leaving the choice of algorithm and representation to the coding agent.
Task compilation similarly moves general-purpose reasoning and iterative development out of the runtime loop, producing a reusable specialist that executes independently.

Partial evaluation specializes a computation using information available before execution~\citep{futamura1999}.
Program synthesis constructs an implementation from requirements on its behavior~\citep{gulwani2017}.
In Minecraft, for example, the specification fixes the crafting goal, the time limit and the controls.
The coding agent chooses and tests a procedure for finding wood, mining stone and crafting the pickaxe.

\section{State-Centric Task Compilation}
\label{sec:method}

Task compilation leaves open how the specialist maps its history $h_t$ to an action.
We first describe how a coding agent builds a stateful specialist in \method.
We then examine how the state interface supports reuse across goals and local recompilation.

\subsection{Constructing a Stateful Specialist}
\label{sec:zep}

Visual observations often contain task-irrelevant detail, while control depends on a smaller set of task-relevant distinctions that may need to persist over time.
To connect these observations to decisions, we ask the coding agent to design a task-state and memory module $\Z$, a visual encoder $E$ and a control policy $P$.
Together they form the specialist
\begin{equation}
  \Sspec^\star=(\Z,E,P).
  \label{eq:zep}
\end{equation}

\textbf{Visual encoder $E$.}
Given the current image $I_t$ and an optional goal $g$, the encoder extracts visual evidence $e_t$.
For example, the Minecraft encoder locates trees and reads visible inventory slots.
To extract such evidence, the agent can combine image processing, template matching, optical character recognition, pretrained features from DINOv3~\citep{simeoni2025} and task-specific predictors.

\textbf{Task state and memory $\Z$.}
When several trees are visible, the encoder may detect all of them.
To track the one the player chose earlier, the specialist maintains a state $z_t\in\Zspace$.
In Minecraft, this state also records the validity of the inventory estimate and the stage of the task.
Formally, $\Z=(\Zspace,\UZ,z_{\mathrm{init}})$ specifies the state space, the update rule and the initializer.
All episode-specific information retained across steps and available to control belongs to $\Z$, wherever it is implemented.
The agent can represent the state with explicit fields, learned representations or both.

\begin{figure*}[t]
  \centering
  \includegraphics[width=0.99\linewidth,trim=0 0 0 78bp,clip]{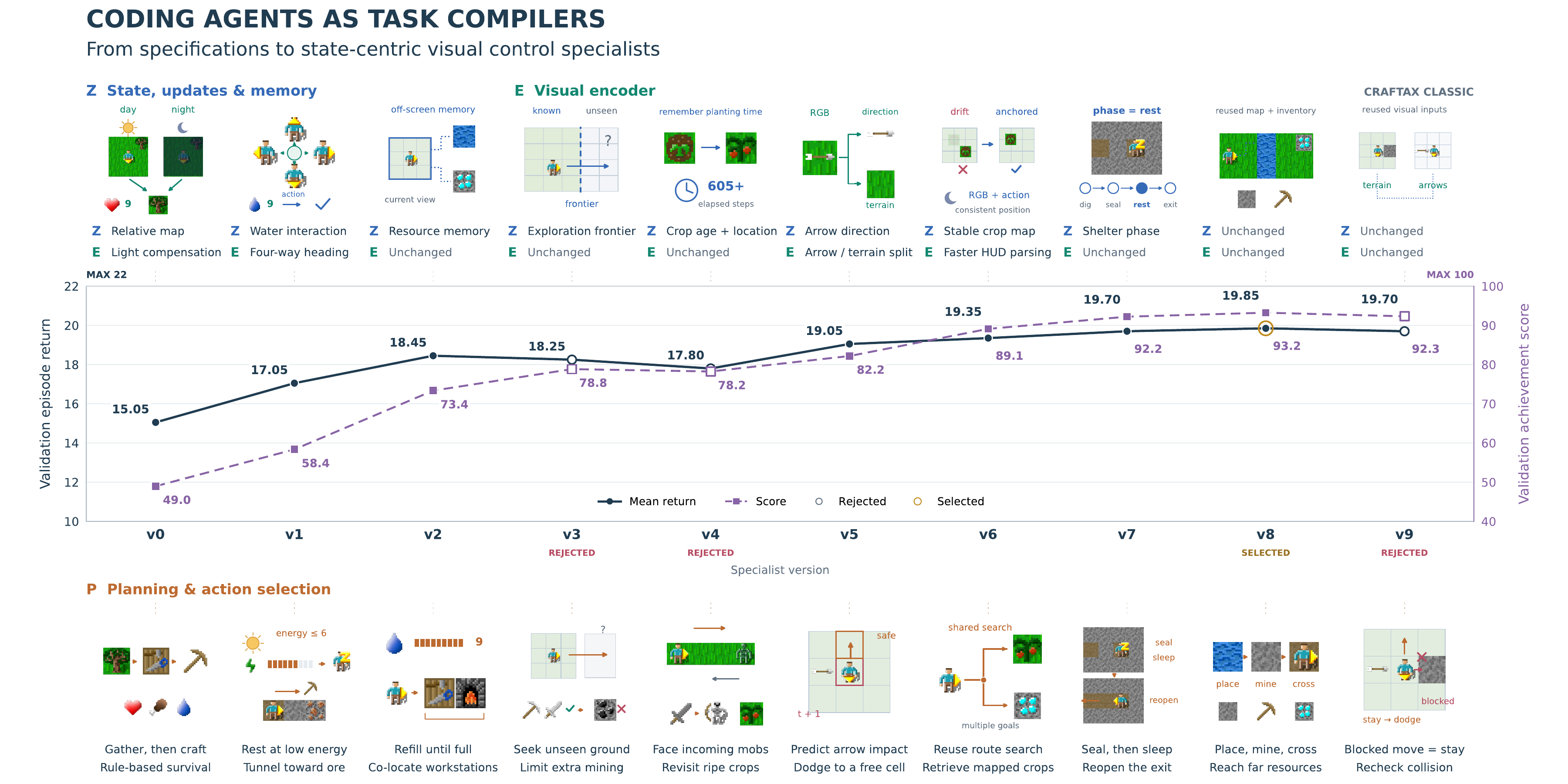}
  \caption{\textbf{Compiled Astra-2 improves through coordinated changes to perception, memory, and control.} The agent keeps a revision only if it raises mean return on 20 validation worlds. Both v3 and v4 have higher achievement scores but lower mean returns than v2, so the agent builds v5 from v2. We deploy v8, which has the highest mean return.}
  \label{fig:craftaxfull}
\end{figure*}

\textbf{Planning and control $P$.}
Given $z_t$ and $g$, the policy selects an action by following a procedure, searching over actions or planning with learned dynamics.
For example, the inventory estimate helps the policy decide whether to gather more wood or start crafting.

\textbf{Execution.}
At the start of an episode, the specialist extracts $e_0=E(I_0;g)$ from the first image.
It then initializes $z_0=z_{\mathrm{init}}(e_0;g)$ and takes action $a_0=P(z_0;g)$.
At each subsequent step $t\geq 1$, it computes
\begin{equation}
  \begin{aligned}
    e_t &= E(I_t;g),\\
    z_t &= \UZ(z_{t-1},e_t,a_{t-1};g),\\
    a_t &= P(z_t;g).
  \end{aligned}
  \label{eq:loop}
\end{equation}
For example, after a mining action, $\UZ$ can use the inventory reading to check whether the player collected wood.
The state evolves while the program remains fixed.

\textbf{Compilation.}
To illustrate how the coding agent builds a specialist, we follow the Astra-2 run in Craftax (Figure~\ref{fig:craftaxfull}).
The specification asks the agent to maximize game return using RGB observations and native actions.
Given the available resources and budget, the agent first builds a runnable specialist $(\Z,E,P)$ (v0), jointly designing visual extraction, state maintenance, and control. It then executes the specialist on development tasks and inspects episode returns, images, actions, and maintained state to identify failures.

These findings guide revisions to the relevant components and the information passed between them.
The agent compares the candidate with its parent on the same tasks.
If the candidate improves on its parent, the agent tests it on the validation worlds.
It keeps the candidate if mean validation return increases and otherwise resumes from the parent.
After development, we freeze the version with the highest validation return (v8) for independent execution on new worlds.

\subsection{Compatibility at the State Interface}
\label{sec:interface}

Compatibility is functional: a replacement is compatible when it supplies the information expected by retained components through their existing interfaces.
This compatibility boundary determines which components can remain frozen when runtime goals or perception change.
A modular controller shares this property only when a module boundary coincides with the observation mechanism; modularity by task step does not ensure it, since each skill can carry its own perception and cross-step variables.
\method fixes the boundary in that place: control reads maintained state rather than pixels, and cross-step information resides in $\Z$ (Appendix~\ref{app:layout_example}).
This lets the skills for gathering wood and crafting tools share one inventory estimate.

To reuse these skills, a new reader must distinguish an empty slot from one it cannot read.
Otherwise, the same update could erase an item the player still holds.
More generally, a compatible encoder preserves the meaning of the evidence that $\Z$ expects, including units, coordinates and conventions for missing values.
In Minecraft's 30-minute diamond task, specialists built with the ZEP requirement earn higher mean rewards (Section~\ref{sec:same_agent}).

\subsection{Goal Generalization and Local Recompilation}
\label{sec:local_recompilation}

For any goal $g\in\mathcal G_\sigma$, we can run the same program with $g$ as input.
For example, in PushObj we change the shape depicted in the goal image while keeping the target pose fixed.
We test this form of reuse on shapes held out during development.

In contrast, a change in appearance may require revising the program.
In local recompilation, the agent revises only selected components of the frozen specialist.
For example, the agent can replace $E$ with a compatible encoder $E'$,
\begin{equation}
  (\Z,E,P)\longrightarrow(\Z,E',P).
  \label{eq:extractor_replace}
\end{equation}
The state update, reset rules and policy then remain unchanged.
By contrast, a new objective, a goal outside the compiled task family, or a newly required decision-relevant distinction may require changing $\Z$ and the control components that depend on it as well.

\begin{table*}[t]

    \caption{\textbf{The choice of coding agent matters for specialist quality.} Each row reports one independent specialist build in (a) or one RL training run in (b).
Reward is the mean episode return $\pm$ sample SD across worlds. Score aggregates achievement rates (0--100).
We report wall-clock hours for compilation and H800 GPU-hours for training. Dashes mark unavailable or inapplicable entries.}
    \label{tab:craftax}
    \centering
\fontsize{8}{9}\selectfont
\medmuskip=1mu
\setlength{\tabcolsep}{1.15pt}
\renewcommand{\arraystretch}{1.0}
\begin{minipage}[t]{0.447\linewidth}
\centering
\textbf{(a) Specialists compiled by coding agents}\par\smallskip
\begin{tabular*}{\linewidth}{@{\extracolsep{\fill}}lrrrrrr@{}}
\toprule
Compiler & Version & Reward & Median & Score & \shortstack[r]{Compile\\(h)} & \shortstack[r]{API\\(\$)}\\
        \midrule
        Luna-1 & v3 & $9.49\pm2.03$ & 10.10 & 15.75 & 1.29 & 0.74\\
        Luna-2 & v2 & $6.05\pm2.12$ & 6.10 & 7.02 & 1.66 & 1.24\\
        Luna-3 & v3 & $8.52\pm2.47$ & 9.10 & 15.63 & 1.14 & 0.74\\
        \midrule
        Sol-1 & v9 & $9.65\pm2.96$ & 10.10 & 22.10 & 1.17 & 6.43\\
        Sol-2 & v8 & $11.53\pm3.05$ & 12.10 & 24.78 & 1.91 & 14.20\\
        Sol-3 & v9 & $9.71\pm2.22$ & 10.10 & 18.25 & 1.46 & 13.30\\
        \midrule
        Astra-1 & v8 & $17.03\pm2.68$ & 18.10 & 68.42 & 0.87 & 18.93\\
        Astra-2 & v8 & $\mathbf{19.45\pm1.92}$ & \textbf{20.10} & \textbf{91.03} & 1.58 & 31.06\\
        Astra-3 & v8 & $\underline{18.45\pm2.64}$ & \underline{19.10} & \underline{84.71} & 0.98 & 23.87\\
\bottomrule
\end{tabular*}
\end{minipage}\hfill%
\renewcommand{\arraystretch}{1.67}%
\begin{minipage}[t]{0.534\linewidth}
\centering
\textbf{(b) Visual reinforcement-learning baselines}\par\smallskip
\begin{tabular*}{\linewidth}{@{\extracolsep{\fill}}lrrrrrr@{}}
\toprule
Policy & Update & Reward & Median & Score & \shortstack[r]{Train\\(GPU-h)} & \shortstack[r]{API\\(\$)}\\
        \midrule
        CNN-PPO & 1997 & $16.08\pm2.97$ & 16.10 & 55.21 & $\approx48$ & ---\\
        CNN + GRU & 3978 & $16.86\pm2.17$ & --- & 63.60 & $\approx80$ & ---\\
        Qwen3-VL-8B PPO & 368 & $10.08\pm2.02$ & 10.10 & 17.30 & $\approx144$ & ---\\
        Qwen3-VL + GRU & 303 & $10.42\pm2.30$ & --- & 17.21 & $\approx123$ & ---\\
        Qwen3-VL, four frames & 368 & $10.86\pm1.93$ & --- & 19.16 & $\approx387$ & ---\\
        Qwen3-VL + text memory & 81 & $4.42\pm1.21$ & --- & 4.25 & $\approx67$ & ---\\
\bottomrule
\end{tabular*}
\end{minipage}
\end{table*}

\section{Experiments}
\label{sec:experiments}

\begingroup
\setlength{\parskip}{2.5pt}
We study task compilation through three research questions covering specialist construction, localized recompilation and generalization, and real-time deployment.

\noindent\textbf{RQ1 (Craftax).} \emph{How do coding-agent choice and iterative construction affect specialist performance, and how efficiently do frozen specialists execute after compilation?}

\noindent\textbf{RQ2 (Pushing).} \emph{Can state-centric interfaces support localized recompilation, and can changing only the task specification improve generalization to unseen object geometries?}

\noindent\textbf{RQ3 (Minecraft).} \emph{Can compiled specialists complete tasks across diverse worlds in a real-time, open-world game under a fixed wall-clock budget?}
\par\endgroup

\subsection{(RQ1) Construction and Execution in Craftax}
\label{sec:craftax}

\textbf{Task and metrics.}
We first study task compilation in Craftax Classic~\citep{matthews2024}, a survival game with 22 achievements spanning resource gathering, crafting and combat.
In each procedurally generated world, the specialist receives $144\times144$ RGB images and chooses among 17 native actions for up to 10,000 steps.

We select versions by mean episode return (Reward) on the validation worlds.
This return equals the number of new achievements plus $0.1$ times the change in health, with a maximum of 22.
To evaluate achievement coverage, we also report the benchmark Score, a shifted geometric mean of achievement success rates (0--100).

\textbf{Coding agents.}
We run GPT-5.6-Luna, GPT-5.6-Sol~\citep{openai2026gpt56} and GPT-6-Astra~\citep{openai2026astra} at xhigh reasoning effort.
To compare these agents, we ask each to build three specialists independently from scratch with the same prompt and development schedule.
For each build, we select a version on 20 validation worlds and evaluate it on 100 test worlds (see Appendix~\ref{app:craftax_compilers}).

\begin{table*}[t]

\caption{\textbf{The state interface supports both local repair and frozen reuse.} Entries are success rates (SR95@300, \%) over 300 test seeds per condition or shape. Panel (a) shows six of eleven conditions. We average severities within each family, then average the four families shown, excluding clean images. Each row in (b) reports one of three independently built programs, selected by validation on the development shapes. The last column averages its success rates on S, V, C and A.}
\label{tab:robust}
\centering
\fontsize{8}{9}\selectfont
\thickmuskip=1mu
\setlength{\tabcolsep}{1.15pt}
\renewcommand{\arraystretch}{1.0}
\begin{minipage}[t]{0.49\linewidth}
\centering
\textbf{(a) PushT. Local recompilation under visual shifts}\par\smallskip
\begin{tabular*}{\linewidth}{@{\extracolsep{\fill}}lrrrrrrrr@{}}
\toprule
Method & Clean & \multicolumn{2}{c}{Noise} & \multicolumn{2}{c}{Blur} & Brightness & Object & \shortstack[r]{Macro-\\average}\\
\cmidrule(lr){3-4}\cmidrule(lr){5-6}
 & & $\sigma=20$ & $\sigma=30$ & $\sigma=1.5$ & $\sigma=3$ & $\times0.25$ & color & \shortstack[r]{(four\\families)}\\
\midrule
Frozen & 99.67 & 0.33 & 0.00 & 87.33 & 2.00 & 0.00 & 0.00 & 11.21\\
E-only & --- & \textbf{100.00} & \textbf{100.00} & \textbf{100.00} & 99.67 & \textbf{99.67} & \textbf{100.00} & 99.88\\
Full & --- & \textbf{100.00} & \textbf{100.00} & \textbf{100.00} & \textbf{100.00} & \textbf{99.67} & \textbf{100.00} & \textbf{99.92}\\
\bottomrule
\end{tabular*}
\end{minipage}\hfill%
\begin{minipage}[t]{0.491\linewidth}
\centering
\textbf{(b) PushObj.
Generalization to unseen shapes}\par\smallskip
\begin{tabular*}{\linewidth}{@{\extracolsep{\fill}}llrrrrrr@{}}
\toprule
& & & \multicolumn{4}{c}{Held-out shapes} & Held-out\\
\cmidrule(lr){4-7}
Development & Specification & T & S & V & C & A & macro SR\\
\midrule
T & Standard & \textbf{100.00} & 0.00 & 0.00 & 0.00 & 0.00 & 0.00\\
T & + Generalization & 99.33 & 83.67 & 86.00 & 22.00 & 83.00 & 68.67\\
\midrule
T/L/Z/+ & Standard & 98.00 & \textbf{89.00} & 91.00 & 54.00 & 88.00 & \textbf{80.50}\\
T/L/Z/+ & + Generalization & 96.00 & 25.00 & \textbf{97.67} & \textbf{95.00} & \textbf{96.67} & 78.58\\
\bottomrule
\end{tabular*}
\end{minipage}
\end{table*}

\textbf{Baselines.}
To compare the specialists with visual reinforcement learning (RL), we train policies with the same reward and seed splits (see Appendices~\ref{app:visual_rl} and~\ref{app:memory_rl}).
Specifically, we use proximal policy optimization (PPO) to train a convolutional neural network (CNN) from scratch and to adapt Qwen3-VL-8B with LoRA.
As the specialists retain information across steps, we also train both policies with a 512-dimensional gated recurrent unit (GRU).
For Qwen, we also test a four-frame window and writable text memory based on MemAgent~\citep{yu2025memagent}.

\begin{figure}[!t]
  \centering
  \includegraphics[width=\linewidth]{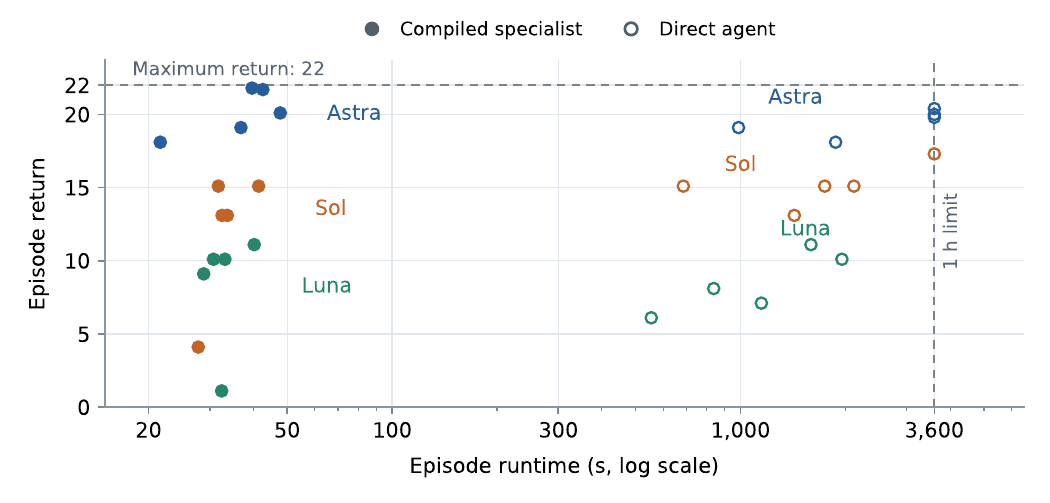}
  \caption{\textbf{Compiled execution is faster; retained capability varies.} Each point represents one episode on one of five shared test worlds. We select each specialist by validation return. The compiled Astra specialist attains similar return to direct control at much shorter runtime, while Sol trades return for speed; runtime covers the full execution loop on a log scale.}
  \label{fig:craftax_efficiency}
\end{figure}

\textbf{The choice of coding agent affects the return of the compiled specialist.}
As shown in Table~\ref{tab:craftax}, the Astra specialists achieve mean test returns of 17.03--19.45.
All three Astra compilations exceed every visual RL baseline, including the memory-enabled variants, so episode memory alone does not close the gap; the strongest, CNN+GRU, reaches 16.86 Reward.
In contrast, all six Luna and Sol specialists fall below the single-frame CNN.
This advantage for Astra comes at a higher API cost per build.

\textbf{Astra-2 makes its largest gains in the first two revisions.}
To examine how revisions affect return, we trace Astra-2, the run with the highest validation return (Figure~\ref{fig:craftaxfull}).
Using the game's public rules and artwork, Astra builds a first version (v0) that matches textures under varying light and maintains a relative map for gathering and crafting.
The next two versions improve mean validation return from 15.05 to 18.45.
Specifically, v1 checks the previous action and looks for water to infer whether drinking succeeded even when the thirst indicator is full.
In v2, the specialist uses its map to revisit resources that have gone off screen and places workstations together.

Astra then addresses hazards observed during play.
For example, v5 distinguishes arrows from terrain and tracks their direction to anticipate impacts.
To prevent deaths during sleep, Astra adds a shelter phase in v7 to seal the entrance before resting and reopen it afterward.
We select v8 with a mean validation return of 19.85 (see Appendix~\ref{app:astra2_iterations}).
Together, these revisions show that compiled specialists can be iteratively improved through inspectable changes linking observed failures to visual evidence, maintained memory, and control decisions.

\textbf{Compilation reduces episode runtime for all three agents.}
For each agent, we select the specialist with the highest mean validation return.
We then compare this specialist with the agent playing directly at xhigh effort.
In direct play, the agent selects one native action per image.
We time both players on the same five test worlds from the first image until termination or the one-hour limit.
This includes model calls and environment steps.
Figure~\ref{fig:craftax_efficiency} shows substantially shorter episode runtimes across families. The compiled Astra specialist runs episodes approximately $70\times$ faster on average, with a slightly higher mean Reward on these worlds.

This comparison also lets us estimate how many episodes offset the API cost of construction.
At the recorded API rates, direct play with Astra costs an estimated \$16.16 per episode (see Appendix~\ref{app:craftax_efficiency}).
In comparison, building Astra-2 costs \$31.06, and all three builds cost \$73.85.
Once frozen, the specialists play without API calls.
As a result, the API charges for two episodes of direct play cover the cost of building Astra-2, and five cover all three builds.

\begin{table*}[t]

    \caption{\textbf{Local execution supports closed-loop control within a fixed time budget.} All methods play the same 30 held-out worlds.
SR is the success rate (\%).
We average confirmation time $t$ (s) over successes, using the end of the inventory scan for specialists and screenshot capture for direct play.
We compute s/gesture by dividing total elapsed time (up to 300 seconds per episode) by the total number of executed gestures.
The F3 overlay displays pose and target information.}
    \label{tab:realtime}
    \centering\renewcommand{\arraystretch}{0.98}\small
    \setlength{\tabcolsep}{3pt}
    \begin{tabular*}{\linewidth}{@{\extracolsep{\fill}}lccrrrrrrr@{}}
        \toprule
        & & & \multicolumn{2}{c}{Crafting table} & \multicolumn{2}{c}{Wooden pickaxe} & \multicolumn{2}{c}{Stone pickaxe} & \\\cmidrule(lr){4-5}\cmidrule(lr){6-7}\cmidrule(lr){8-9}
        Policy & $n$ & Agent compute$^\ddagger$ & SR$\uparrow$ & $t\downarrow$ & SR$\uparrow$ & $t\downarrow$ & SR$\uparrow$ & $t\downarrow$ & s/gesture$\downarrow$\\
        \midrule
        \multicolumn{10}{@{}l}{\textit{Ordinary RGB}}\\
        \method (w/o F3) & 30 & $O(1)$ & 66.7 & 118.3 & \underline{66.7} & 135.5 & \underline{30.0} & 207.1 & 0.382\\
        Astra (xhigh) & 30 & $O(n)$ & 66.7 & 187.4 & 36.7 & 203.5 & 13.3 & 244.2 & 4.368\\
        Astra (medium) & 30 & $O(n)$ & \textbf{96.7} & 171.8 & \textbf{70.0} & 194.0 & \underline{30.0} & 269.3 & 3.655\\
        \midrule
        \method (F3 overlay) & 30 & $O(1)$ & \underline{83.3} & 81.6 & \textbf{70.0} & 96.3 & \textbf{60.0} & 174.1 & \textbf{0.374}\\
        \bottomrule
    \end{tabular*}
    \par\smallskip\raggedright\small $^\ddagger$ We count only the coding agent's computation over $n$ worlds at a fixed budget per episode.
The agent builds a specialist once. In direct play, it chooses actions in every world.

\end{table*}

\subsection{(RQ2) Recompilation and Reuse in Object Pushing}
\label{sec:robustness}

We next examine which parts of a specialist the agent can reuse.
In PushT~\citep{chi2023}, the specialist pushes and rotates a T-shaped block to match a goal image.
We perturb the current and goal images together in PushT and vary the object shape in PushObj.
For each condition or shape, we evaluate the specialist on 300 test seeds.
We report the fraction of episodes in which the object covers at least 95\% of the target area within 300 steps (SR95@300).

\textbf{Revising only the encoder restores success under changes in appearance.}
To test local recompilation (Equation~\ref{eq:extractor_replace}), we start with the same Astra specialist built on clean images.
We either run this program unchanged (Frozen), let the agent revise only the encoder (E-only) or let it revise any component (Full).
For each perturbation family, E-only and Full share the same development data and validation opportunities.
As shown in Table~\ref{tab:robust}(a), the frozen specialist succeeds in nearly all clean episodes.
However, it rarely succeeds under severe noise or blur and fails in all episodes with the dimming or recoloring shown.
Across these four families, mean success increases from 11.21\% for Frozen to 99.88\% for E-only, close to 99.92\% for Full.
In particular, the agent can reuse the original state update, policy and learned dynamics across these visual changes.
The state interface thus supports local repair of visual extraction while preserving the compiled control solution.

In a separate study, E-only also matches Full under noise at a lower mean API cost (see Appendix~\ref{app:local_repair}).
Similarly, all six encoder repairs in Craftax meet the recovery target under changes in appearance.
When the PushT block becomes heavier, the agent improves success from 46\% to 88.7\% by revising only the policy (P-only).
Across these tasks, local recompilation costs \$0.10--0.85 per repair.

\textbf{The benefit of specifying generalization depends on which shapes Astra sees during development.}
To study transfer without recompilation, we ask Astra to build PushObj specialists on T alone or on four shapes (T, L, Z and $+$).
The standard specification asks Astra to maximize success on the development shapes.
For each set, we also test a specification that adds a requirement to handle unseen shapes.
We then select one of three independent builds by validation success on the development shapes and test the frozen program on four unseen shapes (S,~V,~C~and~A).

When Astra sees only T, the requirement increases mean success on unseen shapes from 0 to 68.67\% while preserving high success on T (Table~\ref{tab:robust}(b)).
Multishape development improves transfer under either specification, with no further macro-average gain from the requirement.
We see the same pattern when we average over all three builds per condition (see Appendix~\ref{app:push}).
A generalization requirement can therefore improve transfer without adding development geometries, with the largest benefit under T-only development.

\begin{table}[!b]
  \caption{\textbf{Requesting ZEP in Minecraft.} Astra builds two programs per prompt at high effort, with ten hours per build. Both play the same 20 worlds with F3 and a 30-minute limit per episode. Milestone counts cover all 40 episodes per prompt.}
  \label{tab:same_agent}
  \centering\small
  \renewcommand{\arraystretch}{1.12}
  \setlength{\tabcolsep}{3pt}
  \begin{tabular*}{\linewidth}{@{\extracolsep{\fill}}lrr@{}}
    \toprule
    & No requirement & ZEP required\\
    \midrule
    Reward, run 1 & 250.70 & 337.25\\
    Reward, run 2 & 255.30 & 440.10\\
    \midrule
    Wooden pickaxe & 33/40 & 30/40\\
    Iron ore & 15/40 & 21/40\\
    Iron pickaxe & 13/40 & 18/40\\
    Diamond & 1/40 & 4/40\\
    \bottomrule
  \end{tabular*}
\end{table}

\begin{table*}[t]
  \caption{\textbf{Task compilation in robotics and games.} \method prescribes the state interface. The choice of coding agent and the implementations of the visual encoder~$E$ and control policy~$P$ can vary.}
  \label{tab:related}
  \centering
  \renewcommand{\arraystretch}{1.15}
  \setlength{\tabcolsep}{5pt}
  \begin{tabularx}{\linewidth}{@{}l*{3}{>{\raggedright\arraybackslash}X}@{}}
    \toprule
    Study & Construction procedure & Inputs and resources & Evaluation\\
    \midrule
    RHO & Uses reflective evolutionary search over policy repositories & Supplied primitives for perception, planning and control & Robot manipulation under varying task conditions\\
    \addlinespace
    GaP & Composes a graph of robot skills and refines its subgraphs in simulation & RGB-D observations and \mbox{51 supplied skills} & Automation as object geometry and pose vary\\
    \addlinespace
    Agentic Push-T & Iteratively revises a procedural pushing controller & Ground-truth state or object poses estimated from RGB using color segmentation & Pushing letter-shaped objects (A--Z) into their target poses\\
    \midrule
    \method & Uses feedback from trial runs to revise the state and memory module~$\Z$, visual encoder~$E$ and control policy~$P$ & Raw RGB processed by an agent-built encoder, with no LLM or VLM calls at run time & Execution time in Craftax, transfer to unseen shapes, local repairs in PushT and real-time control in Minecraft\\
    \bottomrule
  \end{tabularx}
\end{table*}

\subsection{(RQ3) Real-Time Control in Minecraft}
\label{sec:realtime}

While Craftax waits for an action, Minecraft continues to run as the player decides.
To test control under this constraint, we give each player five minutes to craft a stone~pickaxe in each of 30 unseen worlds.
We compare both specialists with Astra playing directly at medium and xhigh effort (Table~\ref{tab:realtime}).
All players see screenshots and use a keyboard and mouse (see Appendix~\ref{app:minecraft}).

\textbf{The RGB specialist matches Astra at medium effort while acting more frequently.}
With ordinary RGB, the F3-free specialist matches direct Astra at medium effort in final-task success (30.0\%) and exceeds Astra at xhigh (13.3\%).
The second specialist reads pose and target information from the F3 overlay and uses a different orientation estimator.
This version succeeds in 60.0\% of the worlds.
Both specialists take about 0.38 seconds per gesture, including the time to interpret screenshots and send commands.
In contrast, direct play takes 3.7--4.4 seconds per gesture.
The same code and assets serve all 30 worlds with zero online API use, concentrating coding-agent computation in construction. Task compilation therefore combines task completion in unseen worlds with frequent local interaction under the deadline and reuse across deployments.

\subsection{Ablation Study on the ZEP Requirement}
\label{sec:same_agent}

We prescribe the state interface to support reuse and local recompilation.
Does this requirement also affect initial performance?
To answer this question, we compare two prompts while holding the model, effort, budget and evaluation fixed within each task.
Specifically, one prompt requires the agent to use ZEP and document its interfaces.
The other leaves both choices to the agent (see Appendix~\ref{app:same_agent}).

In Craftax, GPT-6.1-Sol at xhigh effort has one hour to build each specialist.
Across three builds per prompt, mean test returns are similar with and without the requirement (20.03 and 19.75).
To test the same requirement in Minecraft, we give each specialist 30 minutes to obtain a diamond.
Astra builds two specialists per prompt, and we evaluate all four on the same 20 worlds (Table~\ref{tab:same_agent}).

\begin{samepage}
\textbf{Both Minecraft specialists built with the ZEP requirement earn higher mean rewards than either specialist built without it.}
While results vary at early milestones, the specialists built with the requirement reach the iron pickaxe and diamond more often across the 40 episodes per prompt.
The prescription thus preserves construction quality on Craftax and helps most when visual parsing is hard and the task chain is long.\par
\end{samepage}

\section{Related Work}
\label{sec:related_work}

\textbf{Coding agents as task compilers.}
Code as Policies, Voyager and WorldCoder use language models to build policy programs, reusable skills and executable world models, respectively~\citep{liang2022,wang2023,tang2024}.
The compiler analogy has also appeared in practitioner discussions~\citep{dash2026compilers}.
Recent work studies how coding agents build controllers through interaction (Table~\ref{tab:related}).
RHO searches over policy repositories and GaP composes graphs of robot skills~\citep{elmaaroufi2026,chen2026gap}.
CaP-X examines how the primitives available to the agent affect its programs~\citep{fu2026capx}.
RACaP continues to call a language model during execution~\citep{li2026racap}.

Taken together, prior work and emerging practice point to a common construction--artifact--execution pattern.
We formalize this pattern as \emph{task compilation} (Section~\ref{sec:prelim}) and develop \method to make state-mediated reuse and localized recompilation boundaries explicit.

\textbf{Constructing and executing programs.}
FunSearch and AlphaEvolve search over executable programs~\citep{romeraparedes2024funsearch,novikov2025alphaevolve}.
Eureka and Text2Reward generate reward functions for training policies~\citep{ma2024eureka,xie2024text2reward}.
The specialist can use a visuomotor policy or a predictive model~\citep{chi2023,kim2024openvla,black2024pi0,zhou2025dinowm} and execute action chunks asynchronously~\citep{black2025}.

\textbf{State interfaces and reuse.}
VoxPoser and ReKep use structured representations to connect perception and control~\citep{huang2023voxposer,huang2024rekep}.
Self-supervised policy adaptation updates visual features during deployment while retaining the action head~\citep{hansen2021deployment}.
In \method, the agent revises the encoder before deployment and preserves the inputs expected by the state update.

The visual Push-T controller of \citet{xie2026pusht} also uses segmentation and geometric fitting.
Their agent practices on letters from across the alphabet.
We restrict development to one or four shapes and withhold the same four test shapes when we vary the specification.
Their alphabet task requires 90\% coverage within 720 steps. We require 95\% within 300~steps.

\section{Limitations and Conclusion}
\label{sec:conclusion}

\textbf{Limitations.}
A new objective may require information missing from the task state.
In this case, the agent may have to revise both the state representation and the policy.
We evaluated task compilation in games and simulated manipulation tasks.
The same-agent comparisons use only two or three constructions per condition.

\textbf{Conclusion.}
We proposed task compilation to separate the construction of a visual controller from its execution.
To build such a controller, a coding agent used the task specification and feedback from trial runs.
In Craftax, for example, Astra-2 and direct Astra achieved similar mean returns, but Astra-2 took much less time per episode.
The state interface in \method also supported two forms of reuse in object pushing.
A frozen PushObj specialist handled unseen shapes through new goal images.
In PushT, local recompilation let the agent adapt to visual changes by revising only the encoder.
In Minecraft, a frozen specialist crafted a stone pickaxe in unseen worlds within five minutes.
General-purpose computation can thus be concentrated in development and its cost amortized across repeated task-specific executions.

\label{main-text-end}

\clearpage
\section*{Impact Statement}
Task compilation can lower the cost of repeatedly running a visual controller.
The same specialist can also repeat an error across deployments.
We study simulated manipulation tasks and games, without experiments on human subjects or collection of personal data.
Applying these controllers outside the evaluated environments would require assessing the consequences of failures and providing appropriate human oversight.
Third-party software, pretrained models and game assets remain subject to their respective licenses.

\section*{AI Disclosure Statement}
The authors developed the conceptual framework and experimental design.
Coding agents implemented the specialists and helped write evaluation and analysis scripts.
We describe the models and settings in Section~\ref{sec:experiments} and the appendices.
The authors also used generative AI to organize experimental records, analyze results, search the literature, prepare figures and tables, draft and revise the manuscript and obtain feedback on earlier drafts.
We checked the reported values against the experimental records.
The authors are responsible for the interpretation of the results and the claims in this paper.

\clearpage
\appendix
\onecolumn
\section{Construction settings and prompt}
\label{app:implementation}
We provide each coding agent with the task specification, permitted resources, runtime interfaces, development and validation tasks, and selection rules.
The Craftax comparison uses three independent runs each of GPT-5.6-Luna, GPT-5.6-Sol and GPT-6-Astra at xhigh effort.
The main pushing study uses GPT-6-Astra at xhigh effort. Appendix~\ref{app:controls} specifies the models for the prompt and repair comparisons.
We freeze the code and assets after construction and reset memory at the start of each episode.
Task-specific protocols appear in Appendices~\ref{app:craftax_compilers}, \ref{app:push}, and~\ref{app:minecraft}.

\subsection{Construction-prompt template}
\label{app:construction_prompt}
The template summarizes the construction requests. Braces mark task-specific values.
Some original prompts group the state update with planning and control in $P$.
Throughout this paper, $\Z$ denotes the stored state and its update and reset rules, wherever the code implements them.
Appendix~\ref{app:same_agent} describes the two prompts that vary whether the agent must specify and document these interfaces.

\begingroup\small
\begin{verbatim}
You are {model}, with reasoning effort {effort}.
Construct a visual control specialist for {task} using
{initial_workspace_and_permitted_resources}.

Build E: visual evidence extraction; Z: state, memory, recursive
updates and reset; P: planning and control. Use {runtime_inputs}
and {action_interface}. Reset episode memory between episodes.
Deploy frozen code and assets independently of the coding agent.
Keep evaluator-only information outside the runtime interface.

Fix {environment}, {dev/validation/test_splits}, {metrics},
{episode_limit}, {construction_budget}, and {selection_rule}.
Build a runnable initial specialist. On each development batch,
inspect RGB, actions and maintained state; identify a failure,
revise the relevant components, and compare parent and candidate.
Record the actual parent, component changes, evidence, results,
and resource use. Check compatibility of retained components.
Submit candidates under {validation_protocol}; retain rejected
versions and restore the complete incumbent after rejection.

At {stopping_rule}, freeze the validation-selected artifact and
run {test_protocol}. Save code/assets, hashes, exact prompts,
human interventions, per-episode results, costs, and commands.
\end{verbatim}
\endgroup

\textbf{Revision history.}
We track which components read and write the state and how each version updates and resets it.
We distinguish runtime inputs from visual assets and supervision used in development.
Revision histories vary in detail. For Astra-2, we track the code and results for every version and identify the parent of each revision (Appendix~\ref{app:astra2_iterations}).

\section{Craftax: construction and execution}
\label{app:craftax_compilers}
\subsection{Environment, metrics, and compilation protocol}
The nine runs in Table~\ref{tab:craftax} comprise three independent starts each of GPT-5.6-Luna, GPT-5.6-Sol, and GPT-6-Astra at xhigh effort.
Each starts from an empty workspace and the installed game.
Craftax Classic 1.6.1 uses $64\times64$ maps, 17 native actions, and \texttt{make\_craftax\_pixel\_renderer(16)}, producing $144\times144$ RGB including the HUD.
Episodes end at death or 10,000 steps, with auto-reset disabled.
Specialists receive RGB images, previous actions and their own episode state.
Only the evaluator receives rewards, seed identities and the native game state.

Native Reward is $G=\sum_t[(C_{t+1}-C_t)+0.1(H_{t+1}-H_t)]$, where $C_t$ counts achievements and $H_t$ is health.
With initial and maximum health nine, Reward is bounded above by 22.
The benchmark Score $S$ aggregates success rates for all 22 achievements, including those never attained.
We compute
\begin{equation}
p_j=\frac{100}{n}\sum_{i=1}^{n}\mathbf{1}[\text{episode }i\text{ attains }j],
\qquad S=\exp\!\left(\frac1{22}\sum_{j=1}^{22}\log(1+p_j)\right)-1.
\label{eq:craftax_score}
\end{equation}
Here $p_j$ is a percentage.
A terminal episode score instead applies $\exp(k\log101/22)-1$ to that episode's achievement count $k$.
In the Craftax tables, $\pm$ denotes the sample standard deviation across worlds.

\textbf{Development and selection.}
Development uses seeds 1000--1099, validation 2000--2019, and test 3000--3099.
We fix the ten development batches of five seeds before construction using the following code.
\begin{verbatim}
rng = np.random.Generator(np.random.PCG64(42))
dev_schedule = [rng.choice(np.arange(1000, 1100), 5,
                replace=False).tolist() for _ in range(10)]
\end{verbatim}
Batches may overlap.
The first runnable version, v0, establishes the initial validation return.
Each subsequent version compares its accepted parent and candidate on the current batch, inspecting RGB trajectories, actions, and maintained state.
Failed trials retry that batch.
The first strict improvement in development return triggers one submission on 20 validation worlds.
A candidate replaces its parent only if the unrounded mean validation return improves.
Validation exposes aggregate return and acceptance.
Construction allows up to ten submissions, continuing through plateaus within the resource budget.
The selected artifact is frozen before the 100-world test.
Table~\ref{tab:craftax} reports test Reward, median, Score, and construction time and API cost.

\textbf{Differences across runs.}
The construction runs differ in how they derive random keys.
Astra-2, Luna-2, and Sol-1 use \texttt{PRNGKey(seed)} with one \texttt{fold\_in} per step.
Astra-1 uses nested folding.
Luna-1/3 and Sol-2 split repeatedly.
Sol-3 splits before reset and Astra-3 folds before reset.
As a result, some worlds or transitions differ even though all runs use the same seed lists.

After validating v1, Luna-1 inspected a validation trajectory.
Two of the 20 validation runs for v2 failed with an indexing error. The mean for this rejected version covers the 18 completed runs.
Luna-1 used batch 4 to develop v3. It validated v0 and ran the scheduled batch 3 check for v3 only after validating and testing v3.
Luna-2 restored its selected version after an accidental edit and reproduced the returns, episode lengths and achievements on all 100 test worlds.
Luna-3 used an extra development seed and repeated validation for v3. Its validation statistics cover 20 distinct seeds.

\subsection{Astra-2: iterative improvement}
\label{app:astra2_iterations}
Astra-2 uses GPT-6-Astra (xhigh), \texttt{codex-cli} 0.155.1, and the game's public rules and artwork.
Its evaluator sets \texttt{day\_length=300} and \texttt{always\_diamond=true}.
Reset uses \texttt{PRNGKey(seed)}, and step $t$ uses \texttt{fold\_in(PRNGKey(seed),t+1)}.
CPU evaluation uses five-episode batches and eight cores per worker, with four workers for the final test.
Table~\ref{tab:astra2_iterations} gives all ten submissions.
Figure~\ref{fig:craftaxfull} illustrates their implemented changes.

\begin{table}[!htbp]
\centering\small
\caption{Astra-2 submitted versions. Each development comparison uses the current five-seed batch. Validation always uses seeds 2000--2019. The parent is the retained artifact, so v4 and v5 both branch from v2. Return selects versions. Score is reported separately.}
\label{tab:astra2_iterations}
\setlength{\tabcolsep}{3pt}
\begin{tabular*}{\linewidth}{@{\extracolsep{\fill}}llrrrrl@{}}
\toprule Version & Parent & Parent dev & Candidate dev & Val return & Val Score & Decision\\
\midrule
v0 & --- & --- & 13.30 & $15.05\pm3.03$ & 48.96 & Accept\\
v1 & v0 & 11.70 & 14.70 & $17.05\pm2.61$ & 58.35 & Accept\\
v2 & v1 & 17.30 & 17.70 & $18.45\pm1.50$ & 73.35 & Accept\\
v3 & v2 & 18.30 & 19.10 & $18.25\pm2.32$ & 78.83 & Reject\\
v4 & v2 & 17.50 & 17.50 & $17.80\pm2.58$ & 78.24 & Reject\\
v5 & v2 & 18.70 & 18.90 & $19.05\pm1.15$ & 82.18 & Accept\\
v6 & v5 & 16.70 & 16.90 & $19.35\pm1.48$ & 89.11 & Accept\\
v7 & v6 & 19.10 & 20.30 & $19.70\pm1.31$ & 92.21 & Accept\\
v8 & v7 & 18.70 & 19.10 & $19.85\pm1.33$ & 93.23 & Accept (selected)\\
v9 & v8 & 17.50 & 18.70 & $19.70\pm1.50$ & 92.31 & Reject\\
\bottomrule
\end{tabular*}
\end{table}

\textbf{Initial state and early gains (v0--v2).}
V0 matches sampled tile pixels to public textures, compensates for lighting, reads HUD digits, and maintains relative position, terrain, visits, and interaction flags.
Shortest paths and crafting priorities yield 15.05 validation Reward.
To avoid drinking repeatedly, v1 uses the previous action and visible water to infer whether drinking succeeded even when the thirst indicator is full.
Heading extraction, mining access, and rest timing also change, raising validation Reward to 17.05.
V2 retrieves remembered off-screen water and minerals, retains a refill intention, and colocates the furnace with a usable crafting table.
Validation reaches 18.45.

\begin{samepage}
\textbf{Visual evidence and recursive memory (v5--v6).}
V5 detects directional arrows using opaque sprite pixels and masks them during terrain recognition.
The resulting projectile grid supports next-cell prediction and dodging.
Revised weapon preparation accompanies the gain to 19.05.
In v6, the specialist struggles to harvest crops reliably despite tracking plant locations and ages.
At night the visual alignment shifts the map, making a remembered table appear as water and invalidating a crop after 85 steps.
Replacing whole-window registration with displacement inferred from the previous neighboring cells, collision evidence, and action stabilizes these coordinates.
The same crop memory can then guide revisits, and validation reaches 19.35.
\par\end{samepage}

\textbf{Coordinated recovery and reuse (v7--v8).}
V7 responds to deaths during sleep by maintaining shelter coordinates, preparation/rest/exit phase, timestamps, and timeouts.
Control excavates a dead end, seals its entrance, rests, and reopens it, with combat or projectile avoidance able to interrupt preparation.
Validation rises to 19.70.
V8 addresses minerals blocked by water: when inventory contains stone and a wooden pickaxe, planning admits water edges at cost four and control executes place--mine--cross.
It reuses the map, inventory, and encoder, reaching 19.85 and selecting v8.

\textbf{Rejected revisions.}
V3's exploration changes, v4's crop and combat changes, and v9's blockage-aware dodging pass development but reduce validation return, so each restores its parent.
V4's submission is triggered by an unrounded development gain of $1.49\times10^{-9}$ despite a rounded tie.
Four additional trials stop before validation.
Two v2 candidates return 17.10/15.70 against parent 17.30, and two v6 candidates return 16.70/13.70 against parent 16.70.

\textbf{Evaluation.}
We ran 125 development, 200 validation and 100 test episodes. Five worker failures occurred before reset.
After updating the evaluator, we reran five development seeds in reverse order across parallel slots.
For each seed, the metrics, RGB frames, actions and policy memory matched the original run.
Some v7 debug traces stored references to mutable dictionaries, so we reconstructed those traces from the saved frames and code.
The frozen v8 achieved $19.45\pm1.92$ test Reward and 91.03 Score. Each result measures a complete revision, which can change several components at once.

\subsection{Visual reinforcement-learning baselines}
\label{app:visual_rl}
CNN-PPO and Qwen3-VL-8B PPO share the compilation study's task, seed splits, native reward, and 10,000-step cap.
Each trains once on eight H800 GPUs using a single current frame and categorical action sampling.
Stateful compiled specialists additionally retain episode history.
Appendix~\ref{app:memory_rl} adds memory-enabled variants of both baselines.
Training cycles through all 100 development worlds.
Validation occurs approximately hourly, selects by strictly higher mean Reward, and stops after two consecutive non-improvements.
The initial model is eligible.
Evaluation uses one episode per world with action RNG \texttt{numpy.default\_rng(world\_seed+3000000)}.

\textbf{CNN-PPO.}
\label{app:cnn_rl}
The randomly initialized encoder normalizes $144\times144$ RGB inputs to $[0,1]$.
Its three convolutional layers use ReLU activations with 32/64/64 channels, kernel sizes 8/4/3 and strides 4/2/1.
Flattened features feed a 512-unit ReLU layer and separate 17-action and value heads.
All 6,508,210 parameters train.
Orthogonal initialization uses gains 0.01 for the actor, 1 for the critic, and $\sqrt2$ elsewhere.
Update 1997 is selected at 16.65 validation Reward.
Subsequent values 16.55 and 15.70 stop the run.

\textbf{Qwen3-VL-8B PPO.}
\label{app:qwen_rl}
We freeze the backbone, visual encoder and action projection of Qwen3-VL-8B-Instruct~\citep{bai2025qwen3vl}.
We use checkpoint revision \texttt{0c351dd01ed87e9c1b53cbc748cba10e6187ff3b}.
New rank-16 LoRA adapters train the query/value projections in all 36 language-attention layers~\citep{hu2021lora}.
A zero-initialized value head brings trainable parameters to 7,671,809.
The input is the current RGB resized to $288\times288$ by nearest neighbor plus a fixed task/action prompt.
Frozen language-head rows A--Q project the final hidden vector into 17 action logits, sampled at temperature 3.
Update 368 is selected at 10.80 validation Reward.
Updates 391/414 yield 10.00/10.40 and stop training.

\begin{table}[!htbp]
\centering\small
\caption{Visual PPO configurations. Both use eight H800s, 32 environments per GPU, 16,384 transitions per update, constant learning rates, and optimizer $\beta=(0.9,0.999)$, $\epsilon=10^{-5}$. PyTorch 2.6.0 and CPU JAX 0.4.38 provide training and simulation. Qwen uses Transformers 4.57.6 and PEFT 0.18.1.}
\label{tab:visual_rl_config}
\setlength{\tabcolsep}{3pt}
\begin{tabular*}{\linewidth}{@{\extracolsep{\fill}}lll@{}}
\toprule
Setting & CNN-PPO & Qwen3-VL-8B PPO\\
\midrule
Input / sampling temperature & $144\times144$ RGB / 1 & $288\times288$ RGB + prompt / 3\\
Trainable parameters & 6,508,210 & 7,671,809\\
Environments / steps per rollout & 256 / 64 & 256 / 64\\
PPO epochs / global minibatch & up to 4 / 1024 & 2 / 1024\\
Microbatch per GPU / accumulation & 128 / 1 & 16 / 8\\
Optimizer / weight decay & Adam / 0 & AdamW / 0.01\\
Learning rate & $2\times10^{-4}$ & $2\times10^{-5}$ LoRA; $10^{-4}$ value\\
Discount / GAE parameter & 0.99 / 0.8 & 0.99 / 0.95\\
Policy / value clipping & 0.2 / 0.2 & 0.2 / 0.2\\
Entropy / value coefficient & 0.01 / 0.5 & 0.02 / 0.5\\
Precision & FP32; TF32 enabled & BF16; FP32 value head\\
LoRA rank / alpha / dropout & --- & 16 / 32 / 0\\
Selected / final update & 1997 / 3028 & 368 / 414\\
Selected / final transitions & 32,718,848 / 49,610,752 & 6,029,312 / 6,782,976\\
Selected / final active GPU-hours & 32.05 / 48.06 & 129.06 / 145.17\\
\bottomrule
\end{tabular*}
\end{table}

\textbf{Optimization and accounting.}
Both use PPO with GAE~\citep{schulman2015gae,schulman2017ppo}, global advantage normalization, clipped policy/value losses, gradient norm 1, and a 0.06 approximate-KL cutoff within each rollout.
The value loss has internal factor $1/2$ and external weight 0.5.
Death and the time limit use zero bootstrap.
Other rollout boundaries bootstrap from the critic.
Program seed 20260924 and rank-specific sampling streams separate world selection, action sampling, and minibatch shuffling.
CNN's KL cutoff triggers in 2843 of 3028 updates.
Qwen's never triggers.
Active time includes rollout, optimization, CPU simulation, and synchronization, with validation, testing, loading, and saving separate.
Full runs take 6.0075 and 18.1459 hours on eight H800s, or 48.06 and 145.17 GPU-hours.
Table~\ref{tab:craftax} reports approximate totals of 48 and 144 GPU-hours.
Table~\ref{tab:visual_rl_results} gives test results and success rates for each achievement.

\begin{table}[!htbp]
\centering\small
\caption{Visual RL results on the 100 shared test worlds. CNN initialization is random. Qwen initialization is pretrained with LoRA disabled. The trained checkpoints are CNN update 1997 and Qwen update 368. Reward reports mean $\pm$ sample SD. Score aggregates all 22 achievement rates.}
\label{tab:visual_rl_results}
\setlength{\tabcolsep}{3pt}
\begin{tabular*}{\linewidth}{@{\extracolsep{\fill}}lrrrr@{}}
\toprule
Metric & CNN init. & CNN-PPO & Qwen init. & Qwen-PPO\\
\midrule
Reward & $1.40\pm1.31$ & $16.08\pm2.97$ & $0.76\pm1.07$ & $10.08\pm2.02$\\
Benchmark Score & 1.7485 & 55.2098 & 1.3606 & 17.3002\\
Mean episode length & 140.80 & 390.91 & 159.88 & 234.40\\
\midrule
\textit{Achievement SR (\%)} &  &  &  & \\
collect wood & 46 & 100 & 53 & 100\\
place table & 9 & 100 & 1 & 96\\
eat cow & 1 & 87 & 4 & 70\\
collect sapling & 37 & 74 & 69 & 97\\
collect drink & 10 & 82 & 18 & 42\\
make wood pickaxe & 1 & 100 & 0 & 93\\
make wood sword & 1 & 97 & 0 & 67\\
place plant & 29 & 72 & 1 & 92\\
defeat zombie & 0 & 96 & 7 & 83\\
collect stone & 0 & 96 & 0 & 79\\
place stone & 0 & 92 & 0 & 67\\
eat plant & 0 & 0 & 0 & 0\\
defeat skeleton & 0 & 73 & 0 & 21\\
make stone pickaxe & 0 & 93 & 0 & 0\\
make stone sword & 0 & 94 & 0 & 1\\
wake up & 96 & 89 & 13 & 92\\
place furnace & 0 & 85 & 0 & 75\\
collect coal & 0 & 90 & 0 & 23\\
collect iron & 0 & 77 & 0 & 0\\
collect diamond & 0 & 0 & 0 & 0\\
make iron pickaxe & 0 & 36 & 0 & 0\\
make iron sword & 0 & 65 & 0 & 0\\
\bottomrule
\end{tabular*}
\end{table}

\FloatBarrier
\subsection{Execution efficiency after compilation}
\label{app:craftax_efficiency}
We ran three direct agents (xhigh effort) and nine specialists once per world on seeds 3000--3004, for a total of 60 episodes (Table~\ref{tab:craftax_efficiency_all}).
Standard deviations measure variation across worlds.
We selected one version per construction before the five-world evaluation.
For Figure~\ref{fig:craftax_efficiency}, we ranked the three constructions in each family by their mean validation Reward on seeds 2000--2019.
The highest returns were those of Astra-2 (19.85), Sol-2 (12.15) and Luna-1 (10.45).

\textbf{Execution and stopping.}
The environment and images match the compilation study.
Reset uses \texttt{PRNGKey(seed)} and transition $t$ uses \texttt{fold\_in(PRNGKey(seed),t+1)}.
CPU execution uses an x86-64 host with two Intel Xeon Platinum 8458P processors (44 physical cores per socket, 176 logical CPUs in total).
The environment is allocated eight cores, with OMP/OpenBLAS restricted to one thread each.
Direct agents play in five concurrent independent sessions, receiving RGB, their action history, observation index, and termination flag, and choosing one native action per image.
Compiled artifacts run sequentially in separate processes, each with five synchronous episodes and fresh episode memory.
The game advances only when an action is submitted.

Death and the 10,000-step limit applied to all methods. No episode reached the step limit.
For the specialists, we also set a one-hour limit and stopped play once the program earned all 22 achievements.
We gave direct Astra the one-hour limit before play and added the achievement rule during evaluation, before any episode reached all 22 achievements.
For direct Sol, we applied the one-hour cutoff when scoring the recorded trajectory.
All five direct Luna episodes ended in death within an hour.
We excluded ten earlier Astra-2 and Luna-2 episodes from Table~\ref{tab:craftax_efficiency_all} because they used different stopping rules.

\textbf{Timing and API cost.}
We time each episode from the first RGB image until termination or the one-hour cutoff.
Wall-clock time includes reasoning, service and tool delays, waiting and environment steps. The first step includes just-in-time compilation.
We time specialist initialization separately. It takes 6.28--13.04 seconds.
Across specialists, policy calls account for 1.25--6.51 seconds per episode on average.

We use the recorded API rates per million uncached input, cached input and output tokens, in that order.
The rates are Astra \$10/\$1/\$50, Sol \$4/\$0.40/\$20, Luna \$0.20/\$0.02/\$1.20.
We count images as input and reasoning as output, including context compaction in the cost.
Sol's \$33.910178 estimate includes requests logged within the one-hour evaluation window.
Luna's total includes errors during play. A failed tool launch before play cost an additional \$0.040402.
The specialists make no API calls during play. Table~\ref{tab:craftax} gives their construction costs.

\begin{table}[!htbp]
\centering\small
\caption{All current five-seed evaluations. Reward and episode runtime report mean $\pm$ sample SD. Score is the aggregate achievement score. D/T/F denotes death, one-hour timeout, and all-achievement completion. API cost is the five-episode total (USD). $\dagger$ marks Sol's charge for requests logged within the evaluation window.}
\label{tab:craftax_efficiency_all}
\setlength{\tabcolsep}{3pt}
\begin{tabular*}{\linewidth}{@{\extracolsep{\fill}}lrrrrr@{}}
\toprule
Method & Reward & Score & Runtime (s) & D/T/F & API USD\\
\midrule
Astra (direct) & $19.48\pm0.90$ & 76.66 & $2732.38\pm1228.82$ & 2/3/0 & 80.8039\\
Sol (direct) & $15.14\pm1.49$ & 43.02 & $1914.54\pm1079.21$ & 4/1/0 & 33.9102$^\dagger$\\
Luna (direct) & $8.50\pm2.07$ & 16.23 & $1217.61\pm564.18$ & 5/0/0 & 0.9829\\
\midrule
Astra-1 (v8) & $17.30\pm1.64$ & 57.46 & $28.29\pm5.94$ & 5/0/0 & 0\\
Astra-2 (v8) & $20.16\pm1.61$ & 93.56 & $37.69\pm9.86$ & 3/0/2 & 0\\
Astra-3 (v8) & $16.90\pm3.96$ & 74.81 & $34.51\pm15.87$ & 5/0/0 & 0\\
Sol-1 (v9) & $9.90\pm2.28$ & 16.08 & $27.91\pm1.81$ & 5/0/0 & 0\\
Sol-2 (v8) & $12.10\pm4.58$ & 26.38 & $33.41\pm4.99$ & 5/0/0 & 0\\
Sol-3 (v9) & $10.30\pm1.92$ & 16.40 & $40.43\pm10.92$ & 5/0/0 & 0\\
Luna-1 (v3) & $8.30\pm4.09$ & 11.14 & $33.06\pm4.34$ & 5/0/0 & 0\\
Luna-2 (v2) & $6.50\pm1.14$ & 5.01 & $20.55\pm1.64$ & 5/0/0 & 0\\
Luna-3 (v3) & $8.10\pm2.00$ & 10.67 & $22.81\pm1.42$ & 5/0/0 & 0\\
\bottomrule
\end{tabular*}
\end{table}

\clearpage
\section{Pushing: localized recompilation and shape generalization}
\label{app:push}
\subsection{Environment and construction protocol}
\textbf{Task and runtime.}
We use \texttt{gym-pusht} 0.1.6, Gymnasium 1.3.0, Pymunk 6.11.1, Pygame 2.6.1, OpenCV 4.10.0.84, NumPy 1.26.4, and Python 3.10.12.
The specialist receives $224\times224$ RGB images.
Actions specify an absolute pusher target in $[0,512]^2$ at 10\,Hz, with ten 0.01\,s physics substeps per control step.
The goal image renders the object at $[256,256,\pi/4]$ with the pusher hidden.
Specialists receive current/goal RGB and retain their own action history and state.
Code, parameters, and configuration are frozen at test, with memory reset between episodes.
Ground-truth state, rewards, seeds, shape assets, and simulator interfaces remain evaluator-side.

\textbf{Splits and metrics.}
Development uses seeds 1000--1199, validation 2000--2099, and testing 3000--3299.
Methods share saved initial states for the same shape, with separate physics, perturbation, and policy RNG streams.
Coverage is object--target intersection area divided by target area.
SR95@300 counts episodes reaching coverage $\geq0.95$ at initialization or within 300 native control steps, including action-chunk steps.
Episodes stop at first success.
We count policy errors as failures and assign 300 steps to each failed episode when computing mean steps to success.
The study includes 300 clean, 9900 perturbed, and 28,800 shape episodes.

\textbf{Construction and selection.}
GPT-6-Astra (xhigh) builds each specialist in a fresh context and directory with prompt-level resource restrictions.
The encoder uses segmentation, connected components, moments, and contour fitting or registration.
The agent fits a dynamics model to RGB images and actions it collects during development and saves the parameters in JSON or NPZ files.
The controller uses that model to predict the effects of actions.
For visual repairs, the clean encoder can supply pseudo-labels for calibration.
The agent has access to development interactions but no expert demonstrations or pretrained visual backbones.
We rank candidates by validation SR, breaking ties by fewer mean steps to success and then by earlier submission.
We weight severities or development shapes equally.
When we reduced the validation limit from ten submissions to three, A1 had already submitted five candidates. We selected its first submission.
We did not set a common compute budget.

\subsection{Visual perturbations and local recompilation}
The repair study requires at least 98\% success on the clean test set.
The starting specialist succeeded on all 100 validation episodes in one submission and on 299 of 300 clean test episodes (72.08 mean steps, zero policy errors).
Each repair starts independently from this frozen program.

\textbf{Perturbations.}
Each condition modifies both current and goal RGB.
Gaussian noise uses $\sigma=10,20,30$ in 0--255 units, independently per pixel/channel and between current/goal images.
Current noise changes each step.
Goal noise is sampled once per episode.
Gaussian blur uses $\sigma=0.5,1.5,3$ pixels and kernel width $2\lceil3\sigma\rceil+1$.
Brightness multiplies RGB by 0.25, 0.5, or 1.5 before clipping and quantization.
Background recoloring maps $(255,255,255)$ to $(48,48,48)$.
Object recoloring maps $(119,136,153)$ to $(220,60,60)$.
Table~\ref{tab:robust}(a) shows the two higher noise and blur levels, brightness 0.25 and object recoloring.
Its macro SR equally weights displayed families after averaging their severities, excluding clean.
Table~\ref{tab:push_visual_detail} includes all eleven conditions.

\begin{figure}[!htbp]
\centering
{\small\textbf{(a) Current observation}}\par\smallskip
\includegraphics[width=\linewidth]{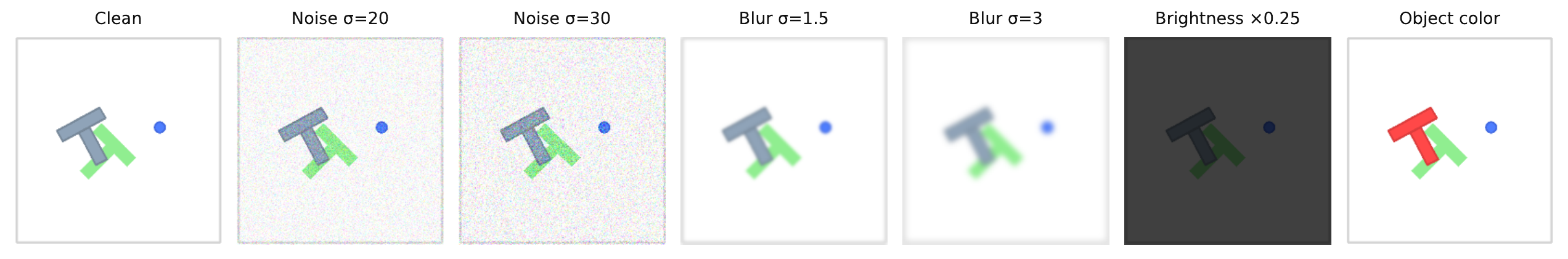}
\par\medskip
{\small\textbf{(b) Goal image}}\par\smallskip
\includegraphics[width=\linewidth]{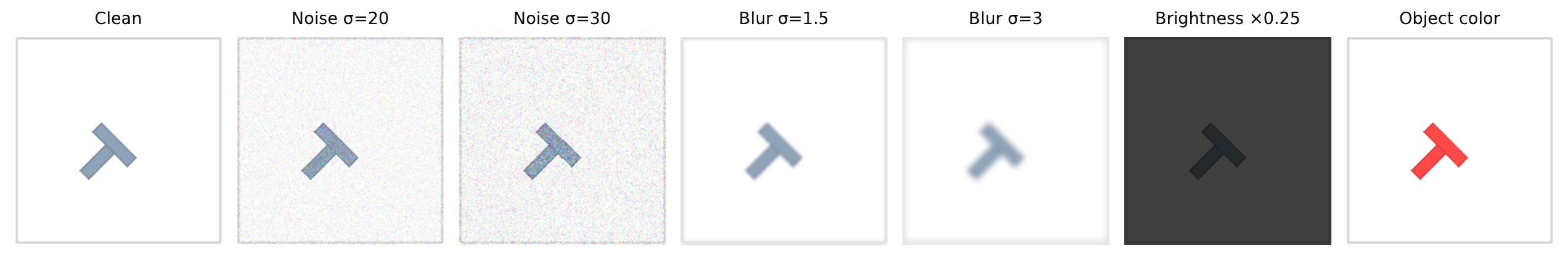}
\caption{\textbf{PushT visual perturbations.} Current and goal RGB under clean inputs and representative perturbations from Table~\ref{tab:robust}(a). Noise, blur, brightness, and object recoloring affect both inputs. Noise is sampled independently. The goal image omits the pusher.}
\label{fig:corruptions}
\end{figure}

\textbf{Revision boundary.}
E-only permits changes to the encoder and its own assets. We freeze the state module, controller, dynamics weights, initialization, downstream configuration and shared dependencies.
The encoder preserves the meaning, units, coordinates and missing-value conventions of its outputs for the current image. $\Z$ stores all cross-step memory.
Full permits edits to any component.
For each perturbation family, both runs start from the same program and share development tasks, synchronized RGB/action data, feedback and validation opportunities.
In the original ten conditions, each run produces one program for all severities in its family (Table~\ref{tab:push_visual_edits}).
The data and feedback hashes matched within all five pairs.
In the E-only runs, the frozen files and output interface stayed unchanged, and the encoder returned the same output for each input across repeated calls and different call orders.

\begin{table}[!htbp]
\centering\small
\caption{PushT success counts and mean steps over 300 seeds per condition. Failures count as 300 steps. For brightness $\times0.25$, we reconstructed the counts from the reported success rates. Dashes indicate missing step counts.}
\label{tab:push_visual_detail}
\setlength{\tabcolsep}{3pt}
\begin{tabular*}{\linewidth}{@{\extracolsep{\fill}}lrrrrrr@{}}
\toprule
& \multicolumn{3}{c}{Successes / 300} & \multicolumn{3}{c}{Mean steps, failures = 300}\\\cmidrule(lr){2-4}\cmidrule(lr){5-7}Condition & Frozen & E-only & Full & Frozen & E-only & Full\\
\midrule
Clean starting specialist & 299/300 & --- & --- & 72.08 & --- & ---\\
\midrule
Noise $\sigma=10$ & 300/300 & 300/300 & 300/300 & 72.12 & 70.30 & 66.84\\
Noise $\sigma=20$ & 1/300 & 300/300 & 300/300 & 299.90 & 70.72 & 66.35\\
Noise $\sigma=30$ & 0/300 & 300/300 & 300/300 & 300.00 & 70.59 & 66.28\\
Blur $\sigma=0.5$ & 299/300 & 300/300 & 298/300 & 71.51 & 70.80 & 72.12\\
Blur $\sigma=1.5$ & 262/300 & 300/300 & 300/300 & 103.61 & 70.45 & 69.87\\
Blur $\sigma=3$ & 6/300 & 299/300 & 300/300 & 296.83 & 71.65 & 69.76\\
Brightness $\times0.25$ & 0/300 & 299/300 & 299/300 & --- & --- & ---\\
Brightness $\times0.5$ & 298/300 & 299/300 & 299/300 & 72.55 & 72.11 & 72.05\\
Brightness $\times1.5$ & 300/300 & 300/300 & 300/300 & 69.69 & 69.72 & 69.54\\
Background color & 299/300 & 299/300 & 299/300 & 71.90 & 72.13 & 71.90\\
Object color & 0/300 & 300/300 & 300/300 & 300.00 & 71.72 & 70.87\\
\bottomrule
\end{tabular*}
\end{table}

\begin{table}[!htbp]
\centering\small
\caption{Validation results and components the agent changed under Full for the original ten conditions. Each run submits once on 100 validation seeds. The brightness multipliers are 0.5 and 1.5.}
\label{tab:push_visual_edits}
\setlength{\tabcolsep}{3pt}
\begin{tabularx}{\linewidth}{@{}lrrrX@{}}
\toprule
Family & Episodes & E-only SR & Full SR & Actual Full edit\\
\midrule
Noise & 300 & 100.00 & 100.00 & $E$, $P$ control settings, associated assets/documentation\\
Blur & 300 & 99.67 & 100.00 & $E$ only\\
Brightness & 200 & 100.00 & 100.00 & $E$, fixed visual parameters, documentation\\
Background color & 100 & 100.00 & 100.00 & Original specialist retained\\
Object color & 100 & 100.00 & 100.00 & $E$ and associated documentation\\
\bottomrule
\end{tabularx}
\end{table}

Averaging over all eleven conditions with equal weight for the five families, we obtain success rates of 52.51\% for Frozen, 99.87\% for E-only, and 99.84\% for Full.
At brightness 0.25, the original specialist fails on all trials while both repairs achieve 99.67\% success.
For this additional condition, the original report gives success rates but no step counts.
Milder brightness changes and background recoloring have little effect on the original specialist.
Under noise, Full also changes the control settings and takes 66.28--66.84 steps on average, compared with 70.30--70.72 for E-only.

\subsection{Specification and development-shape diversity}
Groups A and B use T alone during development, while C and D use T/L/Z/+.
In A and C we ask the agent to maximize SR95@300 on the development tasks.
In B and D we add one sentence, \emph{``At deployment, the specialist should handle object geometries unseen during development.''}
We run three independent constructions per group, using 200 development and 100 validation tasks on the same set of shapes.
Groups A and B generate no development examples beyond T. Groups C and D divide both sets equally among the four shapes.
We test each program on T/L/Z/+/S/V/C/A with 300 seeds per shape. All groups hold out S/V/C/A.

We keep the native T geometry.
For the other shapes, we use DejaVu Sans contours at a height of 140 pixels.
We simplify the contours with a 2-pixel tolerance, center each at its area centroid and preserve holes and concavities.
Collision detection, rendering and scoring use the same geometry.
The goal image supplies the target contour at runtime. All shapes use the same target pose.

\begin{table}[!htbp]
\centering\small
\caption{Shape results: mean $\pm$ sample SD over three independent constructions. SR is in percent. Unsuccessful episodes count as 300 steps. T is seen by all groups. L/Z/+ only by C/D. S/V/C/A are held out for every group. Macro SR weights the four held-out shapes equally.}
\label{tab:push_shape_by_geometry}
\setlength{\tabcolsep}{3pt}
\begin{tabular*}{\linewidth}{@{\extracolsep{\fill}}lrrrr@{}}
\toprule
Shape / metric & A & B & C & D\\
\midrule
T & $99.33\pm0.88$ & $98.78\pm0.96$ & $99.22\pm1.07$ & $98.00\pm2.00$\\
L & $0.33\pm0.58$ & $91.33\pm10.58$ & $99.33\pm0.67$ & $98.56\pm2.22$\\
Z & $0.00\pm0.00$ & $64.33\pm27.82$ & $95.22\pm2.22$ & $96.56\pm2.46$\\
+ & $0.44\pm0.77$ & $6.33\pm5.90$ & $97.56\pm2.52$ & $99.67\pm0.00$\\
\midrule
S & $0.22\pm0.38$ & $49.67\pm29.87$ & $79.78\pm25.45$ & $56.67\pm35.47$\\
V & $0.11\pm0.19$ & $78.22\pm10.72$ & $94.78\pm3.34$ & $92.33\pm7.84$\\
C & $0.00\pm0.00$ & $15.33\pm6.11$ & $48.78\pm14.87$ & $52.56\pm45.02$\\
A & $0.00\pm0.00$ & $86.11\pm9.71$ & $93.11\pm4.54$ & $94.22\pm2.34$\\
\midrule
Held-out macro SR & $0.08\pm0.08$ & $57.33\pm11.09$ & $79.11\pm10.07$ & $73.94\pm14.52$\\
Worst-shape SR & $0.00\pm0.00$ & $15.33\pm6.11$ & $48.78\pm14.87$ & $29.22\pm26.26$\\
Held-out mean steps & $299.87\pm0.13$ & $198.06\pm40.43$ & $186.07\pm24.70$ & $188.89\pm33.02$\\
\bottomrule
\end{tabular*}
\end{table}

Table~\ref{tab:push_shape_by_geometry} reports means and sample standard deviations across constructions.
Within each run, we take the mean and minimum success rates over S/V/C/A to obtain the held-out macro SR and worst-shape SR, respectively.
With T alone, the mean held-out SR is 57.25 percentage points higher with the extra requirement.
Success remains lowest on C.
With four development shapes, both groups achieve higher mean transfer and the extra requirement yields no further gain.

\begin{table}[!htbp]
\centering\small
\caption{Success rates (\%) for the 12 frozen PushObj specialists. Each row represents an independent construction. Each cell covers 300 test seeds.}
\label{tab:push_shape_runs_sr}
\setlength{\tabcolsep}{3pt}
\begin{tabular*}{\linewidth}{@{\extracolsep{\fill}}lrrrrrrrr@{}}
\toprule
Run & T & L & Z & + & S & V & C & A\\
\midrule
A1 & 100.00 & 0.00 & 0.00 & 0.00 & 0.00 & 0.00 & 0.00 & 0.00\\
A2 & 99.67 & 0.00 & 0.00 & 0.00 & 0.00 & 0.33 & 0.00 & 0.00\\
A3 & 98.33 & 1.00 & 0.00 & 1.33 & 0.67 & 0.00 & 0.00 & 0.00\\
\midrule
B1 & 99.33 & 99.33 & 40.00 & 5.33 & 37.67 & 82.67 & 10.00 & 97.00\\
B2 & 99.33 & 95.33 & 94.67 & 12.67 & 83.67 & 86.00 & 22.00 & 83.00\\
B3 & 97.67 & 79.33 & 58.33 & 1.00 & 27.67 & 66.00 & 14.00 & 78.33\\
\midrule
C1 & 100.00 & 100.00 & 97.67 & 98.67 & 51.00 & 96.00 & 32.00 & 94.67\\
C2 & 98.00 & 99.33 & 94.67 & 94.67 & 89.00 & 91.00 & 54.00 & 88.00\\
C3 & 99.67 & 98.67 & 93.33 & 99.33 & 99.33 & 97.33 & 60.33 & 96.67\\
\midrule
D1 & 100.00 & 96.00 & 95.67 & 99.67 & 50.00 & 83.33 & 5.33 & 92.00\\
D2 & 98.00 & 99.67 & 94.67 & 99.67 & 95.00 & 96.00 & 57.33 & 94.00\\
D3 & 96.00 & 100.00 & 99.33 & 99.67 & 25.00 & 97.67 & 95.00 & 96.67\\
\bottomrule
\end{tabular*}
\end{table}

Each row of Table~\ref{tab:robust}(b) uses one program selected by validation SR on the development shapes.
Ties favor fewer steps to success, counting failures as 300 steps.
This selects A1/B2/C2/D3, with validation SRs of 100/100/99/99\% and mean steps of 59.89/72.60/171.59/103.37, respectively.
Table~\ref{tab:push_shape_runs_sr} lists success rates for all 12 runs.

\clearpage
\section{Minecraft: held-out worlds and desktop control}
\label{app:minecraft}
\subsection{Task, splits, and measurements}
All four methods use a Mac mini M4, macOS, and Minecraft: Java Edition 26.3 in Survival mode, Normal difficulty, with Auto-Jump enabled and commands disabled.
The 30 shared test worlds are disjoint from 25 development seeds.
For a given world, we restore the same initial save for each method.
World 15 contains one brown mushroom.
No world starts with a target item.

The 300\,s budget starts after loading and setup.
For compiled specialists, we use the end of the first inventory scan that confirms the item.
For direct play, we use the capture time of the first screenshot showing the item.
A milestone counts only if the recorded time falls within the budget and the final save confirms the milestone.
We compute SR over all 30 worlds and average confirmation times over successful episodes.
Seconds per gesture is $\sum_i\min(T_i,300)/\sum_i A_i$, for wall time $T_i$ and executed keyboard/mouse gestures $A_i$, including reasoning, service/tool waits, capture, and actions.
The \emph{Agent compute} column tracks the coding agent's computation across worlds.
The specialist itself runs locally in each episode.

\subsection{Observation and control interfaces}
\label{app:minecraft_gui}
All methods use $854\times508$ RGB including a 28-pixel title bar.
A native macOS library captures the Java game window.
Python dispatches keyboard/mouse events through \texttt{CGEventPost}, while Accessibility handles focus.
Requested duration segments are capped at one second and each look axis at 180 mouse units.
Foreground checks and input release handle timeout, termination, and focus loss.
World loading and scoring remain evaluator-side.

\textbf{Compiled specialists.}
Both combine frozen DINOv3 ViT-S/16 features~\citep{simeoni2025} and linear region classifiers with OCR, digit/HUD templates, and pixel rules.
The F3-assisted specialist reads the displayed pose and targeted block.
The F3-free specialist tracks its relative heading and calibrates pitch from actions and image motion.
Inventory and crafting use task-specific GUI routines, fixed slot coordinates, and encoded recipes.
The specialist detects occupied slots, hovers for Tesseract tooltip OCR, reads counts, allocates ingredients, clicks, and rescans.
An increase in the item count confirms that crafting succeeded.
After up to three unsuccessful checks, the specialist replans.
The slot coordinates, templates and OCR depend on the GUI scale, resource pack and language.

\textbf{Direct Astra.}
At both xhigh and medium effort, Astra sees ordinary RGB screenshots with F3 disabled.
It uses the same keyboard and mouse interface as the specialists but has no access to their OCR or GUI routines.
The xhigh results comprise 24 episodes from one session and six from another.
The medium setting uses 30 episodes from a separate session.
Each session retains its own interaction history.
Only the evaluator has access to the seeds, biome labels, specialist code, other results and hidden scoring.

\subsection{Results by biome}
Table~\ref{tab:minecraft_biome} gives results for all four policies by spawn biome. Table~\ref{tab:minecraft_test_seeds_by_biome} lists the test seeds for the eight biomes.
The 120 episodes comprise one run per policy per world. The overall success rate for each policy weights all 30 worlds equally.

\textbf{Episode endings and scoring.}
With F3, the specialist stopped at the goal 18 times, timed out 11 times and died once.
Without F3, nine episodes ended at the goal, ten timed out, two ended in death and nine ended in program exceptions.
Direct Astra stopped at the goal three times, timed out 25 times and died twice at xhigh effort. At medium effort the counts were five, 24 and one, respectively.
An episode can time out after a milestone has already been confirmed within the time limit.

After two infrastructure interruptions in world 3, we scored the restarted F3-assisted run.
At medium effort, the interface rejected 15 requests that arrived after the episode ended.
For seven late annotations, we used the capture times of the corresponding screenshots, all within the 300-second limit.

\begin{table}[!htbp]
\caption{Minecraft milestones by spawn biome. Each policy runs once per shared test world. SR is the success rate within 300\,s (\%). We average confirmation time $t$ (s) over successes, using the end of the inventory scan for specialists and screenshot capture for direct play. A dash denotes no success.}
\label{tab:minecraft_biome}
\centering\small
\setlength{\tabcolsep}{3pt}
\begin{tabular*}{\linewidth}{@{\extracolsep{\fill}}lrlrrrrrr@{}}
\toprule
& & & \multicolumn{2}{c}{Crafting table} & \multicolumn{2}{c}{Wooden pickaxe} & \multicolumn{2}{c}{Stone pickaxe}\\\cmidrule(lr){4-5}\cmidrule(lr){6-7}\cmidrule(lr){8-9}
Spawn biome & $n$ & Policy & SR & $t$ & SR & $t$ & SR & $t$\\
\midrule
Forest & 9 & F3-assisted & 88.9 & 63.0 & 66.7 & 76.7 & 66.7 & 156.5\\
 &  & F3-free & 55.6 & 115.6 & 55.6 & 133.4 & 33.3 & 203.8\\
 &  & Astra (xhigh) & 44.4 & 165.5 & 22.2 & 202.2 & 11.1 & 233.0\\
 &  & Astra (medium) & 100.0 & 164.3 & 66.7 & 179.6 & 44.4 & 279.1\\
Plains & 6 & F3-assisted & 33.3 & 133.5 & 33.3 & 145.7 & 33.3 & 226.3\\
 &  & F3-free & 50.0 & 166.2 & 50.0 & 186.7 & 16.7 & 271.3\\
 &  & Astra (xhigh) & 50.0 & 187.3 & 33.3 & 249.8 & 16.7 & 271.9\\
 &  & Astra (medium) & 83.3 & 205.1 & 50.0 & 246.0 & 0.0 & ---\\
Taiga & 3 & F3-assisted & 100.0 & 43.6 & 100.0 & 52.7 & 66.7 & 153.1\\
 &  & F3-free & 100.0 & 127.3 & 100.0 & 151.4 & 33.3 & 183.0\\
 &  & Astra (xhigh) & 100.0 & 135.9 & 100.0 & 205.4 & 33.3 & 270.7\\
 &  & Astra (medium) & 100.0 & 154.8 & 66.7 & 165.4 & 33.3 & 213.2\\
Savanna & 2 & F3-assisted & 100.0 & 70.9 & 100.0 & 80.4 & 100.0 & 159.4\\
 &  & F3-free & 100.0 & 67.3 & 100.0 & 81.3 & 0.0 & ---\\
 &  & Astra (xhigh) & 50.0 & 136.6 & 50.0 & 192.8 & 0.0 & ---\\
 &  & Astra (medium) & 100.0 & 135.2 & 100.0 & 183.5 & 50.0 & 287.4\\
Jungle & 3 & F3-assisted & 100.0 & 109.3 & 100.0 & 126.2 & 100.0 & 204.6\\
 &  & F3-free & 100.0 & 109.5 & 100.0 & 125.1 & 66.7 & 197.5\\
 &  & Astra (xhigh) & 100.0 & 180.1 & 66.7 & 178.3 & 33.3 & 201.2\\
 &  & Astra (medium) & 100.0 & 195.2 & 66.7 & 198.5 & 33.3 & 232.6\\
Snowy & 4 & F3-assisted & 100.0 & 122.7 & 75.0 & 150.5 & 50.0 & 182.4\\
 &  & F3-free & 50.0 & 138.6 & 50.0 & 150.3 & 25.0 & 281.0\\
 &  & Astra (xhigh) & 100.0 & 260.8 & 0.0 & --- & 0.0 & ---\\
 &  & Astra (medium) & 100.0 & 182.6 & 75.0 & 196.8 & 25.0 & 294.9\\
Swamp & 1 & F3-assisted & 100.0 & 47.0 & 100.0 & 56.7 & 100.0 & 137.8\\
 &  & F3-free & 100.0 & 45.3 & 100.0 & 56.0 & 100.0 & 121.7\\
 &  & Astra (xhigh) & 0.0 & --- & 0.0 & --- & 0.0 & ---\\
 &  & Astra (medium) & 100.0 & 155.6 & 100.0 & 189.0 & 100.0 & 278.8\\
Others & 2 & F3-assisted & 100.0 & 65.5 & 50.0 & 65.4 & 0.0 & ---\\
 &  & F3-free & 50.0 & 122.6 & 50.0 & 134.2 & 0.0 & ---\\
 &  & Astra (xhigh) & 100.0 & 198.0 & 50.0 & 168.7 & 0.0 & ---\\
 &  & Astra (medium) & 100.0 & 134.8 & 100.0 & 191.8 & 0.0 & ---\\
\bottomrule
\end{tabular*}
\par\smallskip\small Overall rates weight the observed biome mixture.
Desert has no sampled worlds.
\end{table}

\begin{table}[!htbp]
\centering\small
\caption{The 30 shared Minecraft test seeds, grouped by spawn biome. All seeds are disjoint from specialist development.}
\label{tab:minecraft_test_seeds_by_biome}
\setlength{\tabcolsep}{4pt}
\begin{tabularx}{\linewidth}{@{}lr>{\raggedright\arraybackslash}X@{}}
\toprule
Spawn biome & $n$ & Test seeds\\
\midrule
Forest & 9 & \mbox{\texttt{4834296712910080402}}, \mbox{\texttt{7291408623162765033}}, \mbox{\texttt{1382187940642021303}}, \mbox{\texttt{98725203191101045}}, \mbox{\texttt{5788054948697208719}}, \mbox{\texttt{-5598672410188875473}}, \mbox{\texttt{-5428637977870121785}}, \mbox{\texttt{-7634404828800179876}}, \mbox{\texttt{515825757778021849}}\\
\addlinespace[3pt]
Plains & 6 & \mbox{\texttt{-3262223252979801651}}, \mbox{\texttt{5317898608262583281}}, \mbox{\texttt{1607951438177922389}}, \mbox{\texttt{7990985454709331423}}, \mbox{\texttt{5323574760380294518}}, \mbox{\texttt{5201429215874031013}}\\
\addlinespace[3pt]
Taiga & 3 & \mbox{\texttt{738531013070951866}}, \mbox{\texttt{-3789465003865386793}}, \mbox{\texttt{5201669397561643650}}\\
\addlinespace[3pt]
Savanna & 2 & \mbox{\texttt{-2110043219135487861}}, \mbox{\texttt{-6753477820431330407}}\\
\addlinespace[3pt]
Jungle & 3 & \mbox{\texttt{7693427745428915804}}, \mbox{\texttt{-7504421814536559417}}, \mbox{\texttt{-1689077412957444709}}\\
\addlinespace[3pt]
Snowy & 4 & \mbox{\texttt{8959897510035123532}}, \mbox{\texttt{-7855385437179703084}}, \mbox{\texttt{-625918394183225546}}, \mbox{\texttt{-1393046942603549186}}\\
\addlinespace[3pt]
Swamp & 1 & \mbox{\texttt{-184617843142904718}}\\
\addlinespace[3pt]
Others & 2 & \mbox{\texttt{8295121936602387515}}, \mbox{\texttt{512576065903896814}}\\
\bottomrule
\end{tabularx}
\end{table}

\FloatBarrier
\section{State interfaces, local recompilation and baselines with memory}
\label{app:controls}
\subsection{Varying the state interface requirement}
\label{app:same_agent}
One prompt asks the agent to organize the specialist as $(\Z,E,P)$ and document the components and their interfaces.
The other omits these two requirements and lets the agent choose its own design, including ZEP.
Within each task, we use the same model, reasoning effort, development budget, development and validation tasks, and test protocol for both prompts.
We compare the initial programs from independent constructions. Appendix~\ref{app:local_repair} describes the repair experiments.

\textbf{Craftax.}
Table~\ref{tab:same_agent_craftax} compares the prompts on 100 test worlds.
For each prompt, GPT-6.1-Sol at xhigh effort builds three specialists with one hour per construction.
This experiment uses the environment and interfaces of Appendix~\ref{app:craftax_compilers} with a different model and budget from Table~\ref{tab:craftax}.

\begin{table}[!htbp]
  \caption{\textbf{Requesting ZEP in Craftax.} GPT-6.1-Sol has one hour to build each program at xhigh effort. The first three rows give each program's mean return over 100 test worlds.}
  \label{tab:same_agent_craftax}
  \centering\small
  \renewcommand{\arraystretch}{1.12}
  \setlength{\tabcolsep}{3pt}
  \begin{tabular*}{0.68\linewidth}{@{\extracolsep{\fill}}lrr@{}}
    \toprule
    & No requirement & ZEP required\\
    \midrule
    Reward, run 1 & 20.57 & 20.50\\
    Reward, run 2 & 20.08 & 20.62\\
    Reward, run 3 & 18.61 & 18.96\\
    \midrule
    Mean over builds & 19.75 & 20.03\\
    \bottomrule
  \end{tabular*}
\end{table}

\textbf{Minecraft.}
Astra at high effort constructs two specialists per condition, each under a 10-hour development budget.
The construction objective is game reward with obtaining a diamond as the final goal.
Reward follows the ObtainDiamond schedule of MineRL~\citep{guss2019minerl}: a sum of one-time milestone rewards that grow along the technology tree (log 1, planks 2, stick 4, crafting table 4, wooden pickaxe 8, cobblestone 16, stone pickaxe 32, furnace 32, iron ore 64, iron ingot 128, iron pickaxe 256, diamond 1024, for a maximum of 1571).
Each specialist plays the same 20 worlds once in the same order, with 30 minutes per episode and access to the F3 overlay through screenshots.
Table~\ref{tab:same_agent_minecraft} gives results for each specialist and pools all 40 episodes per prompt across the two specialists, including failures.
A companion benchmark report also analyzes these 80 diamond episodes.
Table~\ref{tab:realtime} covers the separate five-minute stone-pickaxe task on 30 worlds.

\begin{table}[!htbp]

\centering\small
\caption{\textbf{ZEP requirement in Minecraft.} Each Astra construction uses high effort and a 10-hour budget. Every program plays the same 20 worlds for up to 30 minutes each. Counts give episodes that reach each milestone.}
\label{tab:same_agent_minecraft}
\setlength{\tabcolsep}{4pt}
\begin{tabular}{lrrrrrr}
\toprule
 & \multicolumn{2}{c}{No requirement} & \multicolumn{2}{c}{ZEP required} & \multicolumn{2}{c}{Pooled}\\
\cmidrule(lr){2-3}\cmidrule(lr){4-5}\cmidrule(lr){6-7}
 & \#1 & \#2 & \#1 & \#2 & No requirement & ZEP required\\
\midrule
Mean reward & 250.70 & 255.30 & 337.25 & 440.10 & 253.00 & 388.68\\
Wooden pickaxe & 18/20 & 15/20 & 19/20 & 11/20 & 33/40 & 30/40\\
Stone pickaxe & 18/20 & 14/20 & 19/20 & 11/20 & 32/40 & 30/40\\
Furnace & 17/20 & 13/20 & 19/20 & 10/20 & 30/40 & 29/40\\
Iron ore & 5/20 & 10/20 & 12/20 & 9/20 & 15/40 & 21/40\\
Iron ingot & 5/20 & 8/20 & 12/20 & 8/20 & 13/40 & 20/40\\
Iron pickaxe & 5/20 & 8/20 & 10/20 & 8/20 & 13/40 & 18/40\\
Diamond & 1/20 & 0/20 & 0/20 & 4/20 & 1/40 & 4/40\\
\bottomrule
\end{tabular}
\end{table}

\clearpage
\subsection{Local recompilation: scope, cost, and time}
\label{app:local_repair}
GPT-6.1-Sol at xhigh effort starts each repair from the same frozen program for a given task and shift. We vary which components it may edit.
In PushT, each scope is repeated three times from the same frozen specialist, and each repaired specialist is tested on 100 held-out seeds.
The visual-noise shift ($\sigma=30$) changes appearance only.
The dynamics shift multiplies the object mass by 20 and leaves rendering unchanged.
P-only keeps $E$ and $\Z$ frozen.
Table~\ref{tab:local_repair} reports the results.

\begin{table}[!htbp]

\centering\small
\caption{PushT repairs by GPT-6.1-Sol (xhigh): means over three repairs per scope, each tested on 100 held-out seeds.}
\label{tab:local_repair}
\begin{tabular}{llrrr}
\toprule
Shift & Scope & Test success & API cost per repair & Time\\
\midrule
Visual noise ($\sigma=30$) & E-only & 100\% & \$0.24 & 412\,s$^a$\\
 & Full & 100\% & \$0.38 & 660\,s$^a$\\
\midrule
Object mass $\times20$ (unrepaired: 46\%) & P-only & 88.7\% & \$0.20 & 253\,s$^b$\\
 & Full & 90.3\% & \$0.23 & 369\,s$^b$\\
\bottomrule
\multicolumn{5}{@{}l}{\small $^a$Mean development time. $^b$Mean time to reach the development target.}
\end{tabular}
\end{table}

Under noise, E-only and Full both reach 100\% success. E-only takes less time and costs less on average. API costs range from \$0.19 to \$0.27 for E-only and from \$0.22 to \$0.65 for Full.
Under the mass change, P-only reaches the development target sooner than Full (253\,s versus 369\,s on average) with comparable test success.

\FloatBarrier
\textbf{Craftax appearance shifts.}
All six E-only repairs reached the recovery target across the two changes in appearance (palette and render scale).
The state and control files had the same hashes before and after repair.
On clean worlds, the first specialist tested averaged 20.50 Reward both before and after repair.
E-only and Full repairs of the same specialists took similar time, about 13 minutes.

Across the repairs in PushT and Craftax, API cost per repair ranged from \$0.10 to \$0.85, and no repair took more than 30 minutes.

\subsection{Memory-enabled visual RL baselines}
\label{app:memory_rl}
These variants share the task, seed splits, native reward, 10,000-step cap, and test protocol of Appendix~\ref{app:visual_rl}.
Online memory is kept per environment, carried across rollouts and PPO updates, and reset at episode boundaries.

\textbf{GRU state.} CNN+GRU adds a 512-dimensional GRU cell after the 512-dimensional CNN feature (8,084,146 trainable parameters).
Qwen3-VL+GRU maps the 4096-dimensional hidden state to 512 dimensions, applies a GRU, and adds a zero-initialized projection back to the hidden state, so the initial policy equals the single-frame one (13,442,561 trainable parameters).
Both train with 16-step truncated backpropagation through time without burn-in.
Optimization settings otherwise follow Table~\ref{tab:visual_rl_config}.

\textbf{Four frames.} Qwen3-VL receives the four most recent $288\times288$ frames as separate images, oldest first, padding the first steps with the initial frame.
This run uses 32 H800 GPUs with the same global batch, and a step-based protocol: validation every 376,832 steps, early stopping allowed only after 6,029,312 steps, and a cap of 6,782,976 steps, which it reached.

\textbf{Text memory.} We adapt MemAgent's note-rewriting scheme~\citep{yu2025memagent} to screenshot control with PPO.
Every 16 steps, Qwen uses the current image and the previous note to write a new note of up to 96 tokens for each environment.
The actor uses the note at every step and shares its LoRA parameters and optimizer with the writer.
We train the writer with clipped PPO on the tokens it samples.

\clearpage
\begin{table}[!htbp]

\centering\small
\caption{Memory-enabled visual RL baselines on the 100 shared test worlds. Each configuration is one training run. $\pm$ is the sample SD across test worlds. Steps and GPU-hours cover the complete run. ``selected'' is the validation-selected checkpoint.}
\label{tab:memory_rl}
\setlength{\tabcolsep}{3pt}
\begin{tabular*}{\linewidth}{@{\extracolsep{\fill}}lrrrrrl@{}}
\toprule
Baseline & Reward & Score & Steps (selected / total) & GPUs & Active GPU-h & Stop\\
\midrule
CNN-PPO & $16.08\pm2.97$ & 55.21 & 32.72M / 49.61M & 8 & 48.06 & patience\\
CNN + GRU & $16.86\pm2.17$ & 63.60 & 65.18M / 81.81M & 8 & 80.07 & patience\\
Qwen3-VL, single frame & $10.08\pm2.02$ & 17.30 & 6.03M / 6.78M & 8 & 145.17 & patience\\
Qwen3-VL + GRU & $10.42\pm2.30$ & 17.21 & 4.96M / 5.75M & 8 & 122.72 & patience\\
Qwen3-VL, four frames & $10.86\pm1.93$ & 19.16 & 6.03M / 6.78M & 32 & 386.94 & step cap\\
Qwen3-VL + text memory & $4.42\pm1.21$ & 4.25 & 1.33M / 1.75M & 8 & 67.35 & patience\\
\bottomrule
\end{tabular*}
\end{table}

Recurrent state improves CNN-PPO from 16.08 to 16.86 Reward and from 55.21 to 63.60 Score, with more training steps.
For Qwen, the GRU and four-frame variants change Reward by $+0.34$ and $+0.78$.
The text-memory variant stopped after 1.75M steps, far fewer than the single-frame baseline.
All three Astra specialists in Table~\ref{tab:craftax} (17.03--19.45 Reward) remain above every memory-enabled baseline.

\subsection{Organizing a controller by task step or by state}
\label{app:layout_example}
A controller organized by task step can implement the stone-pickaxe task as follows.
\begingroup\small
\begin{verbatim}
find_tree():    screenshot -> detect log texture -> turn, walk
chop_tree():    screenshot -> crosshair on log? -> hold LMB -> read inventory
craft_planks(): open inventory -> template-match slots -> click
mine_stone():   screenshot -> detect stone texture -> mine
\end{verbatim}
Organizing the same controller around the state interface places perception and memory in separate components.
\begin{verbatim}
E(frame)       -> {log candidates, crosshair target, HUD, inventory}
Z.update(e, a) -> {target tree, inventory, phase, heading, resources seen}
P(z)           -> action for the current phase; reads only z
\end{verbatim}
\endgroup
In the first design, switching resource packs can require editing each skill with its own detector.
In the second, the agent can update $E$ alone if it preserves the interface to the state and policy.
Our Minecraft specialist uses this separation and organizes the policy $P$ by task phase.

\end{document}